\documentclass[journal]{IEEEtran}
\usepackage{times}
\usepackage{graphicx}
\usepackage[caption=false,font=footnotesize]{subfig}
\usepackage{cite}
\usepackage{amsmath,amssymb}
\usepackage{booktabs,array}
\usepackage{algorithm,algpseudocode}
\usepackage[hidelinks,bookmarks=true]{hyperref}

\newtheorem{theorem}{Theorem}
\newtheorem{proposition}{Proposition}
\newtheorem{remark}{Remark}
\newtheorem{assumption}{Assumption}

\hypersetup{
  pdftitle={DeSimplex: Uncertainty-Aware Runtime Assurance Architecture for Learning-Enabled Autonomy},
  pdfauthor={Ran Tao, Minkyung Kim, Xiangyu Zeng, Keisuke Ogawa, Henry Che, Shenlong Wang, Xiaofeng Wang, Naira Hovakimyan}
}

\makeatletter
\let\@IEEEfiguretopskipspace\@empty
\let\@IEEEtabletopskipstrut\@empty
\renewcommand{\@IEEEtablecaptionsepspace}{\vskip\abovecaptionskip\vskip1.5pt}
\renewcommand{\@opargbegintheorem}[3]{\setlength{\topsep}{0pt}\trivlist\item[\hskip\labelsep{\indent\itshape #1\ #2\ (#3):}]}
\makeatother
\begin{document}

\title{DeSimplex: Uncertainty-Aware Runtime Assurance Architecture for Learning-Enabled Autonomy}
\author{\fontsize{9.5}{11.5}\selectfont
  Ran~Tao\raisebox{.7ex}{\scriptsize 1,*}, Minkyung~Kim\raisebox{.7ex}{\scriptsize 1,*},
  Xiangyu~Zeng\raisebox{.7ex}{\scriptsize 1}, Keisuke~Ogawa\raisebox{.7ex}{\scriptsize 1},
  Henry~Che\raisebox{.7ex}{\scriptsize 1}, Shenlong~Wang\raisebox{.7ex}{\scriptsize 1},
  Xiaofeng~Wang\raisebox{.7ex}{\scriptsize 2}, Naira~Hovakimyan\raisebox{.7ex}{\scriptsize 1}\thanks{
    \hspace*{-1em}\textsuperscript{*}\,These authors contributed equally to this work.}\thanks{
    \hspace*{-1em}\textsuperscript{1}\,University of Illinois Urbana-Champaign, Champaign, IL, USA.\newline
    {\scriptsize\ttfamily\{rant3,mk58,xzeng28,hungdc2,shenlong,nhovakim\}@illinois.edu,\newline
    keisukeo1019@gmail.com}}\thanks{
    \hspace*{-1em}\textsuperscript{2}\,University of South Carolina, Columbia, SC, USA.\quad{\scriptsize\ttfamily wangxi@cec.sc.edu}}}
\makeatletter
\IEEEaftertitletext{\vspace{-1.5\baselineskip}\begin{minipage}{\textwidth}
    \centering
    \includegraphics[width=\textwidth]{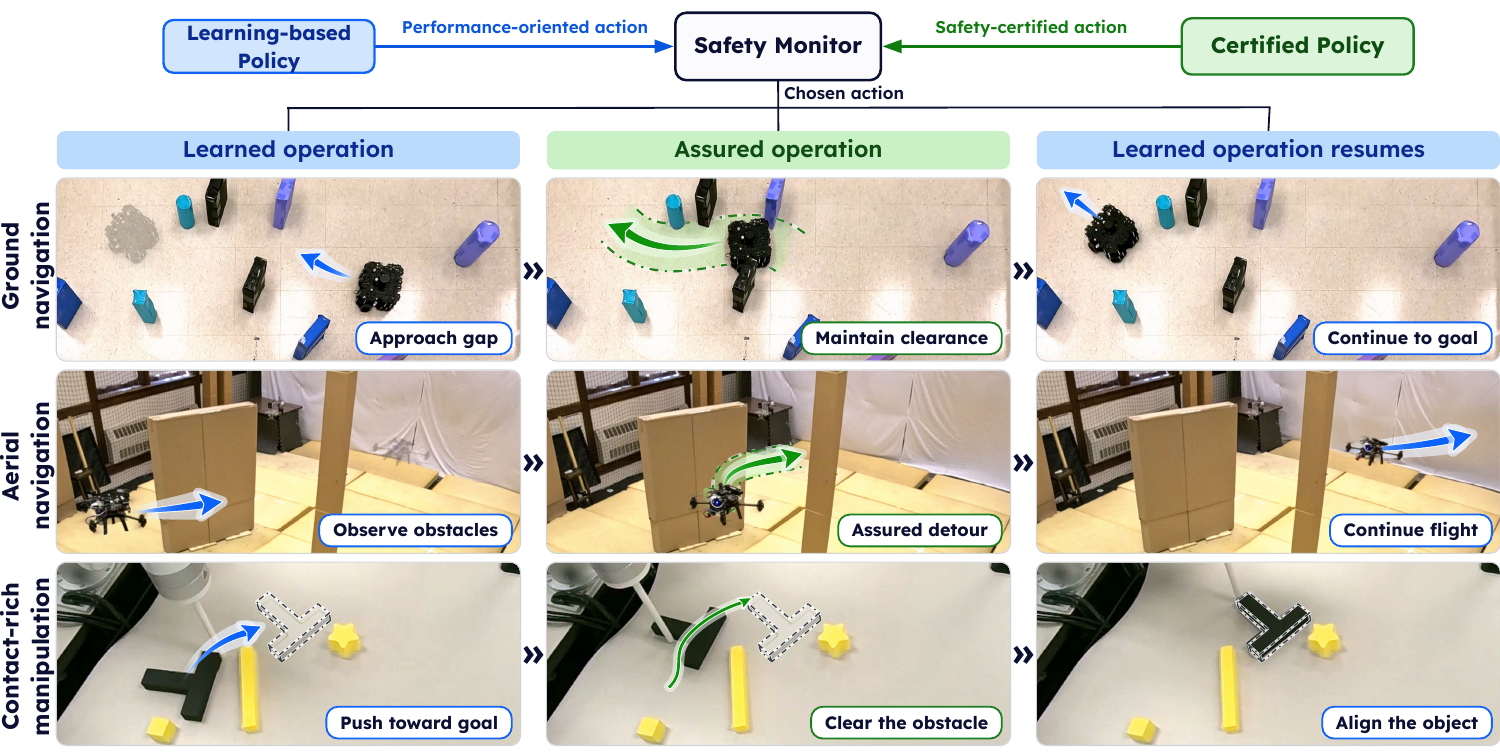}\par
    \setlength{\abovecaptionskip}{3pt}
    \def\@captype{figure}
    \caption{\space DeSimplex overview. A runtime safety monitor supervises a learned policy using an uncertainty-aware autonomy stack. DeSimplex permits proposed actions that preserve recoverability and transfers control to the uncertainty-aware stack when the monitor's checks fail. We demonstrate the architecture on ground navigation, aerial navigation, and contact-rich manipulation.}
    \label{fig:teaser}
  \end{minipage}\par\vspace{1ex}}
\makeatother
\maketitle
\begin{abstract}\setlength{\baselineskip}{9.15pt}\ignorespaces
Learning-enabled autonomy achieves strong empirical performance but can violate safety constraints under uncertainty in real-world.
We present \emph{Data-enabled Simplex (DeSimplex)}, a runtime assurance architecture that supervises a learned policy with an uncertainty-aware autonomy stack.
Within this stack, chance-constrained planning accounts for perception uncertainty through a belief calibrated from data, while robust control handles bounded disturbances in the dynamics.
Feasibility of the resulting optimization problem provides a safety certificate for the stack's next control input and defines the region in which the stack can take over.
The decision logic allows the learned policy to operate beyond this conservative region when a safe return can be certified, and a safety margin governs when the policy may resume control after an intervention.
Under the stated assumptions, we prove that DeSimplex preserves recoverability and satisfies a prescribed collision-risk bound at each step without requiring a safety proof for the learned policy.
In simulation and hardware experiments on ground navigation, aerial navigation, and contact-rich manipulation, DeSimplex reduced the rate of collisions or external flight-safety interventions by \mbox{86--100\%} relative to the learned policy alone.
Mean completion time on successful trials was \mbox{12--51\%} shorter than with the uncertainty-aware stack alone.

\end{abstract}

\section{Introduction}\label{sec:intro}
\begin{figure*}[t!]
\centering
\includegraphics[width=\textwidth]{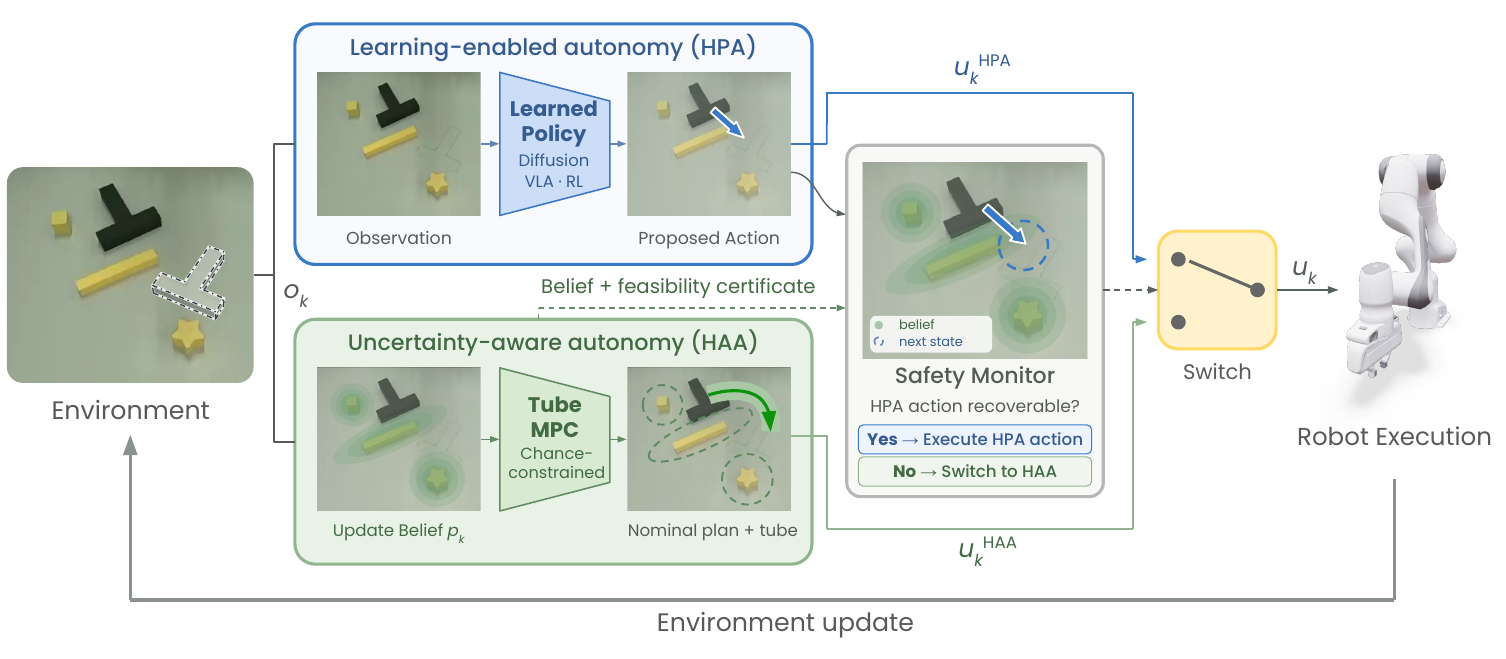}
\caption{\space Overview of the proposed Data-enabled Simplex (DeSimplex) architecture. The learning-enabled autonomy (HPA) proposes an action from the current observation. In parallel, the uncertainty-aware autonomy (HAA) updates an obstacle belief and plans with chance-constrained Tube MPC, which provides its own action and a feasibility certificate. The monitor checks whether the proposed action preserves recoverability and, for re-engagement, whether the safety margin is sufficient. Section~\ref{sec:overview} details the architecture and its components, and Sections~\ref{sec:HAA} and~\ref{sec:decision_logic} state the assurance conditions.}
\label{fig:framework}\label{fig}
\end{figure*}

Learning-enabled autonomy has demonstrated strong performance across a broad range of complex robotic tasks. End-to-end policies directly map sensory observations to control actions~\cite{bojarski2016end,levine2016end,chi2025diffusion}, while vision-language-action (VLA) models support diverse tasks through multimodal training~\cite{pmlr-v229-zitkovich23a,pmlr-v270-kim25c}. Yet strong empirical performance does not itself guarantee safe physical behavior. Perception errors, distribution shift, and unmodeled dynamics can cause safety violations, with consequences for people, equipment, and the surrounding environment. At the same time, overly conservative interventions can limit the performance that motivates the use of learned autonomy. This raises the central question: \emph{how can a robot retain the performance benefits of learned autonomy while maintaining certifiable safety?}

People often rely on experience to perform familiar tasks efficiently, but pay closer attention and act more cautiously when conditions become uncertain or mistakes could have serious consequences. For robots, training can encourage safe behavior but does not, by itself, certify safety during operation. This motivates an explicit runtime mechanism that assesses whether proposed behavior is safe, provides a reliable backup when needed, and determines when learned autonomy can continue or resume.

Safety assurance is challenging because uncertainty propagates through the autonomy pipeline. An erroneous obstacle estimate can invalidate a planned path, while model and tracking errors can make an otherwise safe trajectory unsafe. A backup mechanism must therefore account for uncertainty across perception, planning, and control. Runtime assurance architectures provide a foundation for coordinating task execution and backup behavior. Simplex~\cite{sha2001using}, for example, combines a high-performance controller, a trusted backup controller, and decision logic that transfers control before safe recovery becomes unavailable. Applying this principle at the autonomy level requires safety certificates that account for these coupled uncertainties and support runtime decisions governing learned autonomy.

In this paper, we propose the \emph{Data-enabled Simplex (DeSimplex)} architecture, illustrated in Fig.~\ref{fig:framework}. DeSimplex pairs learning-enabled autonomy with a parallel uncertainty-aware autonomy stack that integrates perception, planning, and control. The central architectural idea is to preserve the ability to recover safe operation while allowing learned autonomy to exploit its performance advantages. When intervention is needed, \emph{recovery} restores the conditions required for the uncertainty-aware stack to provide certified control. \emph{Re-engagement} then returns control to the learned policy once sufficient safety margin and an acceptable action are available.

The learning-enabled stack pursues task performance, while the uncertainty-aware stack explicitly accounts for sensing and dynamics uncertainty to plan motion, control the robot, and provide safety certificates. The uncertainty-aware stack continues to assess safety while the learned policy acts, supplying information for a runtime safety monitor to evaluate proposed actions. Decision logic uses this assessment to coordinate continued learned operation, recovery, and re-engagement. The resulting guarantees hold under the stated assumptions. The term \emph{data-enabled} refers to uncertainty representations estimated or calibrated from data and used in these runtime checks.

\noindent\textbf{Contributions.}
This paper makes the following contributions:
\begin{itemize}
\item \textbf{Autonomy-level runtime assurance.}
We introduce DeSimplex, an architecture that uses safety certificates to decide at runtime whether to execute a learned policy's action. The certificates come from an uncertainty-aware perception, planning, and control stack. The learned policy can be modular or end-to-end, and its internals need no safety proof.

\item \textbf{Uncertainty-aware autonomy formulation.}
We formulate an autonomy stack that propagates perception beliefs into chance-constrained planning and handles bounded dynamics uncertainty through robust control. Under calibrated perception and bounded disturbance in dynamics, uncertainty-aware autonomy provides a one-step probabilistic collision-avoidance certificate.

\item \textbf{Recoverability-based decision logic.}
We derive a decision logic that certifies continued learned operation, invokes recovery when needed, and governs re-engagement. We prove that closed-loop operation under this logic preserves recoverability and satisfies the per-step collision-risk bound.

\item \textbf{Evaluation across robotic platforms.}
We implement DeSimplex for ground navigation, aerial navigation, and contact-rich manipulation, and evaluate each realization in simulation and on hardware. DeSimplex completes more trials than the learned policy alone. On successful trials, it is faster on average than the uncertainty-aware stack alone. These results characterize the benefits of runtime intervention across systems with different dynamics and sensing modalities.

\end{itemize}

\section{Related Work}\label{sec:related_work}

\subsection{Safety Filters and Runtime Monitoring}
\label{sec:rw_runtime}
Runtime safety filters authorize proposed actions by checking constraint satisfaction or the availability of a safe continuation~\cite{hsu2023safety,hobbs2023runtime}. Established approaches include shielding~\cite{alshiekh2018safe}, control barrier functions~\cite{cheng2019end,ohnishi2019barrier,emam2022safe}, Hamilton--Jacobi reachability~\cite{fisac2018general}, and predictive safety certification~\cite{wabersich2021probabilistic}. Active set invariance and backup control barrier functions evaluate finite-horizon backup trajectories~\cite{gurriet2018online,chen2021backup}. Model predictive shielding accepts learned actions when their successors remain recoverable under a backup policy and known dynamics~\cite{bastani2021safe}, while Recovery RL uses a learned safety critic to select between task and recovery policies~\cite{thananjeyan2021recovery}. Closest to our setting, \textit{gatekeeper} commits only to trajectories that reach a backup set under bounded disturbances, state-estimation error, and partial environmental knowledge~\cite{agrawal2024gatekeeper}, and observation-conditioned reachability filters adapt a learned safety value function to sensed obstacles~\cite{lin2025one}. Neither filter uses a calibrated belief over obstacle geometry to bound the collision risk of a proposed action. DeSimplex bases its runtime checks on the online feasibility of its uncertainty-aware stack, with recovery directed toward the resulting feasible set. The certificate carries a calibrated belief over obstacles, and the same stack continues task execution when it takes control.

Runtime monitors assess the reliability of learned autonomy during deployment. KnowNo uses conformal prediction to determine when an LLM-based planner should request human clarification~\cite{ren2023robots}. Task-driven out-of-distribution detection identifies distribution shifts that adversely affect policy performance with statistical guarantees~\cite{farid2025task}, while Sentinel examines temporal action consistency and task progress~\cite{agia2025unpacking}. These monitors indicate when a learned policy should not be trusted, but they do not certify the physical motion that follows. DeSimplex couples monitoring with an uncertainty-aware autonomy stack that takes control when intervention is needed.

\subsection{Uncertainty-Aware Perception, Planning, and Control}
\label{sec:rw_haa}

Uncertainty arises at multiple stages of the autonomy pipeline, from perception errors to model mismatch and external disturbances.
In perception, for example, MUSE learns state estimation error distributions from multimodal measurements~\cite{kim2026muse}, while calibrated semantic fusion mitigates overconfidence in 3D maps~\cite{marques2024overconfidence}.

Various approaches have been developed for safe planning and control under uncertainty.
In motion planning, conformal prediction has been used to construct conservative obstacle representations~\cite{mei2024perceive} and to bound errors in other agents' predicted trajectories~\cite{lindemann2023safe}.
Measurement-robust control barrier functions incorporate bounded state estimation errors into safety constraints~\cite{dean2021guaranteeing,9636584}.
Subsequent work uses conformal prediction to derive probabilistic error bounds under stochastic sensor uncertainty~\cite{yang2023safe}.
FaSTrack computes tracking error bounds via Hamilton--Jacobi reachability~\cite{herbert2017fastrack}.
MPC-based approaches have been widely studied for enforcing safety constraints under uncertainty.
Robust MPC tightens constraints based on bounds on trajectory deviations~\cite{mayne2005robust,tao2024robust,tao2026robustadaptivempcnonlinear}, while stochastic MPC uses probabilistic reachable sets~\cite{hewing2018stochastic}.
In aerial navigation, chance-constrained MPC limits collision risk under localization, sensing, and motion uncertainty~\cite{zhu2019chance}.

Building on these approaches, we develop an uncertainty-aware autonomy stack for DeSimplex. The perception module provides a calibrated belief over obstacles. In Push--T, for example, conformal calibration determines a clearance margin for perception errors. Given this belief, chance-constrained Tube MPC enforces collision-risk constraints under bounded tracking errors. Operating this stack alone prioritizes safety under uncertainty, which may limit task performance.

\subsection{Simplex Architectures}
\label{sec:rw_simplex}
The Simplex architecture coordinates high-performance and trusted controllers through safety-preserving decision logic~\cite{sha2001using}.
Subsequent extensions address faults and changing dynamics~\cite{wang2018rsimplex,mao2023sl1} and introduce modular runtime assurance~\cite{desai2019soter}.
For example, real-time reachability analysis determines whether switching can be safely deferred~\cite{bak2014real}, while Black-Box Simplex verifies and retains safe command sequences at runtime~\cite{mehmood2022blackbox}.
Other variants extend these principles to the supervision of learned controllers~\cite{phan2020neural,cao2024simplex,nesti2026use}.
Much of this work focuses on determining when to transfer between controllers.

Recent Simplex architectures also address perception reliability.
In autonomous driving and vertical landing, Perception Simplex and its variants combine verifiable obstacle detection with bounds on vehicle deceleration to determine safe operating speeds~\cite{bansal2024perception,bansal2024synergistic,bansal2026synergistic}.
The landing system estimates the available deceleration online to account for disturbances~\cite{bansal2024synergistic}, while Synergistic Simplex also supports replanning through safety constraints communicated to the mission planner~\cite{bansal2026synergistic}.
However, jointly certifying a proposed action's collision risk and finite-step recoverability under uncertainty in perception and dynamics remains a challenge.

DeSimplex provides this joint certification at the autonomy level.
Using a data-calibrated belief over obstacles and explicit bounds on dynamics disturbances, DeSimplex determines when learned autonomy can safely operate beyond the immediate feasibility set of the uncertainty-aware autonomy.
Under the stated assumptions, we show that DeSimplex restores feasibility within a finite number of recovery steps while satisfying the prescribed collision-risk bound at each step.

\section{Problem Formulation}\label{sec:problem_formulation}

We consider a robot governed by the discrete-time dynamics
\begin{align}
\label{eq:dynamics}
    x_{k+1} = f(x_k, u_k) + w_k,
\end{align}
where $x_k \in \mathbb R^n$ is the system state,
$u_k \in \mathbb R^m$ is the control input, and $f$ is a known
nominal dynamics model.
The term $w_k \in \mathbf W$ captures disturbances and modeling
uncertainties, with $\mathbf W$ a compact set.

The system is subject to hard state and input constraints
\begin{align}
\label{eq:constraints}
    x_k \in \mathcal X_o, \quad
    u_k \in \mathcal U, \qquad \forall k \geq 0,
\end{align}
where $\mathcal X_o \subset \mathbb R^n$ and
$\mathcal U \subset \mathbb R^m$ are the admissible state and
input sets, respectively.
The former encodes physical and operational limits, such as bounds
on position, velocity, and attitude; the latter captures actuator
limits on thrust, torque, or control effort.

The robot operates in an environment containing obstacles, which are observed through onboard perception. Let $\mathcal Z_k$ denote the onboard sensor measurements at step $k$,
from which obstacle geometry and locations are inferred.
Let $\mathsf O \subset \mathbb R^n$ denote the unknown obstacle set.
Perception uncertainty is represented by the conditional belief
\begin{equation}\label{eq:perception_belief}
    p_k = p(\mathsf O \mid \mathcal I_k),
\end{equation}
where $\mathcal I_k$ contains the state history through step $k$,
sensor measurements $\mathcal Z_0,\ldots,\mathcal Z_k$,
and applied inputs through step $k-1$, all available before
selecting $u_k$.
The robot state is assumed known.
The belief $p_k$ is updated as new measurements arrive. For a belief $p$, $\mathbb P_p$ denotes probability with respect to $\mathsf O\sim p$, and we write $\mathbb P_k=\mathbb P_{p_k}$ for conciseness.

Safety is defined through task-dependent state constraints relative
to the environment.
Here, we consider collision avoidance, $x_k \notin \mathsf O$.
For a user-selected risk level $\varepsilon \in [0,1)$, the runtime
safety requirement is
\begin{equation}\label{eq:safety_objective}
    \mathbb P_k(x_k \in \mathsf O) \leq \varepsilon,
    \qquad \forall k \geq 0.
\end{equation}
The probability is evaluated under the perception belief available at step $k$.

The objective is to enable safe operation of the robotic system while leveraging the performance of the learning-enabled autonomy. Specifically, we seek to enforce \eqref{eq:constraints} and certify \eqref{eq:safety_objective} online, in the presence of both bounded dynamics disturbances and perception uncertainty, while using the learning-enabled autonomy whenever its action can be certified as safe.

\begin{remark}[Task-Dependent Safety Specification]
The notion of safety is inherently task-dependent. In general, safety can be defined through a constraint set that encodes allowable state configurations relative to the environment.
\end{remark}

\emph{Notation}: $\oplus$ and $\ominus$ denote the Minkowski sum and Pontryagin difference, respectively.

\section{DeSimplex Architecture}\label{sec:overview}
DeSimplex couples learning-enabled autonomy with an uncertainty-aware autonomy stack and uses runtime safety checks to coordinate their execution (Fig.~\ref{fig:framework}). We refer to the learning-enabled stack, designed for task performance, as \emph{High-Performance Autonomy (HPA)}. The parallel uncertainty-aware stack provides safety certificates; we refer to it as \emph{High-Assurance Autonomy (HAA)}. A safety monitor and decision logic govern which stack's action is executed.

\emph{High-Performance Autonomy} uses learning-enabled perception, planning, or control to pursue task performance. It may map raw sensor observations directly to actions or use intermediate representations in a modular autonomy pipeline. DeSimplex does not require HPA itself to provide a safety guarantee.

\emph{High-Assurance Autonomy} integrates uncertainty-aware perception, planning, and control. High-Assurance Perception processes sensor observations to update a belief representing uncertainty about the environment. High-Assurance Planning and Control uses this distributional representation, together with dynamics and constraint models, to compute feasible trajectories and control inputs with safety guarantees under the assumptions in Section~\ref{sec:HAA}. Its feasibility certificates also support the safety monitor while HPA operates. HAA is designed for safety rather than task performance, so its formulation deliberately includes conservative requirements: enlarged obstacle margins to cover perception uncertainty, tighter constraints bounded by the tracking error, and a reduced speed limit. A lower speed, for example, allows for a longer reaction delay and reduces the severity of a collision should one occur. These requirements keep the guarantees valid but limit task performance.

\emph{The safety monitor} receives the state, obstacle belief, candidate HPA action, and HAA feasibility information. It checks whether the candidate preserves certified recoverability, whether recovery can reach the HAA safety envelope, and whether sufficient margin exists for re-engagement.

\emph{Decision logic} uses these results to select the input at each control step. It applies the HPA action only when the recoverability check confirms that, after this action, the system can still be brought back to a state from which HAA can take over. If the check fails, the HPA action is rejected. When HAA can take over from the current state, the HAA input is applied. Otherwise, recovery inputs are applied first, for example to decelerate a robot exceeding HAA's speed limit, until HAA can take over. Once the system is sufficiently safe, the decision logic switches back to HPA to restore task efficiency. Section~\ref{sec:decision_logic} details the recovery procedure and switching conditions.

\section{High-Assurance Autonomy}\label{sec:HAA}
HAA is a modular autonomy stack that accounts for perception uncertainty and bounded dynamics disturbances. Perception provides a belief over the environment, which the planner uses to constrain collision risk, while a feedback controller bounds the tracking error between the nominal and actual trajectories. Under the assumptions stated in this section, a feasible HAA solution provides a one-step safety certificate for the corresponding control input.

\subsection{High-Assurance Perception}\label{sec:hap}
High-Assurance Perception (HAP) provides reliable, uncertainty-aware representations of the environment for safety-critical planning and control.
We focus on \emph{obstacle detection uncertainty}, represented
by uncertainty in the obstacle set $\mathsf O$.
The robot state $x_k$ is assumed known, so localization uncertainty
is excluded from the present formulation.
Using the sensor measurements $\mathcal Z_k$, HAP updates
the belief $p_k$ in \eqref{eq:perception_belief}. This belief captures uncertainty arising from measurement error, incomplete observation, and ambiguity in obstacle geometry and location.

\begin{assumption}[Stationary environment]\label{ass:frozen-map}
During each task execution, the environment does not change on its own. External obstacles are stationary in a fixed world frame. In manipulation, the manipulated object is part of the state $x_k$ and moves quasi-statically, i.e., only while it is pushed by the robot. During each planning or certification computation, the current belief $p_k$ is held fixed. It may change at the next observation.
\end{assumption}

\begin{assumption}[Calibrated perception uncertainty]\label{assump:hap_calibration} The belief $p_k$ correctly characterizes the conditional obstacle uncertainty given $\mathcal I_k$ at deployment, wherever a certificate is used.
\end{assumption}

\begin{remark}[Calibration in practice]
In practice, Assumption~\ref{assump:hap_calibration} is supported by sensing modalities with well-characterized noise models and by calibrating the estimation uncertainty from collected error data.
\end{remark}

\begin{remark}[Extension to localization uncertainty]\label{rem:localization_uncertainty}
A more general setting considers joint uncertainty over the system state and the environment, $p(x_k,\mathsf O\mid\mathcal Z_k)=p(x_k\mid\mathcal Z_k)\,p(\mathsf O\mid x_k,\mathcal Z_k)$, in which obstacle uncertainty is coupled with localization uncertainty through the state-dependent transformation of sensor observations. The uncertainty of state estimation can be quantified using existing methods, e.g., MUSE~\cite{kim2026muse}.
\end{remark}

\subsection{High-Assurance Planning and Control}\label{sec:haa}
High-Assurance Planning and Control generates control actions such that the closed-loop system satisfies the safety constraints under both perception and dynamics uncertainty. Its operating requirements are the safety requirement \eqref{eq:safety_objective} and
\begin{equation}\label{eq:haa_constraints}
    x_k\in\mathcal X,\quad
    u_k\in\mathcal U.
\end{equation}
Here, $\mathcal X \subseteq \mathcal X_o$ is the restricted region in which HAA is designed to operate, such as low-speed regimes or maneuvers of limited complexity. It is imposed for safety, as discussed in Section~\ref{sec:overview}, and is therefore more conservative than the physical limits in \eqref{eq:constraints}.

To enforce these requirements, we use Model Predictive Control (MPC), which is well-suited for handling state and input constraints in a receding-horizon framework. Although suitably formulated MPC is inherently robust to small disturbances~\cite{yu2014inherent}, larger uncertainties require explicit treatment. To this end, we integrate stochastic MPC and robust MPC. The key idea is to decouple the two sources of uncertainty: dynamics uncertainty is handled through robust MPC techniques, while perception uncertainty is handled through stochastic formulations with chance constraints.

\subsubsection{Tube MPC for Dynamics Uncertainty}\label{sec:haa_tube_mpc} We use Tube MPC~\cite{mayne2005robust} to enforce the constraints in \eqref{eq:haa_constraints} under bounded dynamics uncertainty. It separates planning from feedback stabilization: the MPC optimization is performed on a nominal disturbance-free system $\bar x_{k+1} = f(\bar x_k, \bar u_k)$, while the input applied to the true system, $u_k = \bar u_k + \kappa(x_k, \bar x_k)$, includes a feedback term that keeps the true trajectory close to the nominal one. Here, $\bar x_k$ and $\bar u_k$ denote the nominal state and input, $x_k$ is the actual system state evolving according to \eqref{eq:dynamics}, and $\kappa$ is an ancillary feedback controller.

For the tracking error $e_k=x_k-\bar x_k$, we assume there exists a symmetric robust positively invariant set $Z$ under the ancillary feedback controller $\kappa$, such that $e_k \in Z$ and $w_k \in \mathbf W$ imply $e_{k+1} \in Z$. Hence, if the initial error satisfies $e_k \in Z$, the error remains bounded for all future time. Equivalently, the true state remains inside a tube centered around the nominal trajectory, $x_k \in \bar x_k \oplus Z$ for all $k \ge 0$. Importantly, this tube property holds for the closed-loop system under the ancillary feedback law and is independent of the MPC optimization.

The MPC optimization uses this tube bound to enforce the original state and input constraints through the tightened nominal constraints $\bar{\mathcal X}=\mathcal X\ominus Z$ and $\bar{\mathcal U}=\mathcal U\ominus\kappa(Z)$, where $\kappa(Z)$ denotes the set of feedback corrections $\kappa(x,\bar x)$ over all admissible state pairs in the planning horizon satisfying $x-\bar x\in Z$. If the nominal state and input satisfy these tightened constraints, the actual state and applied input satisfy $x_k\in\mathcal X$ and $u_k\in\mathcal U$. Similarly, the obstacle set is inflated as $\bar{\mathsf O}=\mathsf O\oplus Z$, so that nominal avoidance implies true avoidance: $\bar x_k\notin\bar{\mathsf O}$ implies $(\bar x_k\oplus Z)\cap\mathsf O=\varnothing$.

\begin{remark}[Ancillary controller and tube]\label{remark:robust_mpc}Existing robust MPC methods can provide the assumed ancillary controller $\kappa$ and invariant set $Z$ for linear systems with additive disturbances \cite{rakovic2005robust-mpc,mayne2005robust}. For nonlinear systems, the required assumptions depend on the tube MPC construction \cite{rakovic2009set,mayne2011tube,yu2013tube}.\end{remark}

\subsubsection{Stochastic MPC for Perception Uncertainty}\label{sec:haa_ocp}
Building on the tube construction, we incorporate perception
uncertainty through a chance constraint on the nominal trajectory.
At time $k$, HAA plans a nominal trajectory $(\bar x_{0:N|k},\bar u_{0:N-1|k})$ over a prediction horizon $N\geq1$ using the current obstacle belief $p_k$, where $\bar x_{i|k}$ and $\bar u_{i|k}$ denote the nominal state and input predicted at time $k$ for step $k+i$.

In standard MPC, the nominal initial condition is set as $\bar x_{0|k}=x_k$. Under Tube MPC, however, the true state $x_k$ is only guaranteed to lie within a tube around the nominal trajectory and may violate the tightened constraint $\bar{\mathcal X}$, so enforcing $\bar x_{0|k}=x_k$ can make the nominal problem infeasible. We therefore treat $\bar x_{0|k}$ as a decision variable and impose the tube consistency constraint $x_k\in\bar x_{0|k}\oplus Z$, which keeps the initial tracking error within $Z$. With task cost $C$, the optimal control problem (OCP) is
\begin{equation}
\label{eq:haa_ocp_tube}
\begin{aligned}
\min_{\bar x_{0:N|k},\, \bar u_{0:N-1|k}} \quad &
C(\bar x_{0:N|k}, \bar u_{0:N-1|k}) \\
\text{s.t.} \quad &\bar x_{i+1|k}=f(\bar x_{i|k},\bar u_{i|k}),\quad i=0,\ldots,N-1, \\
& \bar u_{i|k} \in \bar{\mathcal U}, \quad
 i = 0,\dots,N-1, \\
& \bar x_{i|k} \in \bar{\mathcal X}, \quad
 i = 0,\dots,N, \\
& x_k \in \bar x_{0|k} \oplus Z, \\
& \mathbb P_k
\left(
\exists i \in \{0,\dots,N\} :
\bar x_{i|k} \in \bar{\mathsf O}
\right)
\le \varepsilon,
\end{aligned}
\end{equation}
where $\bar{\mathcal X}$, $\bar{\mathcal U}$, and $\bar{\mathsf O}$ are the tightened constraint sets and the inflated obstacle set of Section~\ref{sec:haa_tube_mpc}.

The chance constraint is joint over the horizon: under the single belief $p_k$, it bounds the probability that any nominal state $\bar x_{i|k}$, $i=0,\ldots,N$, lies in the inflated obstacle set. The obstacle set is not resampled independently at each prediction step. Inflating the obstacle set accounts for deviations within the tracking tube. With a feasible solution $(\bar x^*,\bar u^*)$, the input applied to the closed-loop system in \eqref{eq:dynamics} is $u_k=\bar u_{0|k}^*+\kappa(x_k,\bar x_{0|k}^*)$. Optimality is not required for safety; a verified feasible solution suffices. HAA replans after the next perception update.

\subsection{Feasibility-Based Safety Certification}
Tube tightening connects nominal constraint satisfaction to the actual system, while the perception belief determines the collision constraint. Feasibility of \eqref{eq:haa_ocp_tube} is a condition on the current state $x_k$. The constraints $x_k\in\bar x_{0|k}\oplus Z$ and $\bar x_{0|k}\in\bar{\mathcal X}$ imply $x_k\in\mathcal X$. The chance constraint bounds the probability that the initial nominal state $\bar x_{0|k}$ lies in the inflated obstacle set; since $x_k\in\bar x_{0|k}\oplus Z$, this implies $\mathbb P_k(x_k\in\mathsf O)\leq\varepsilon$. From such a state, these components provide the following certificate for the first applied input.

\begin{theorem}[One-step safety certification]\label{thm:safety_cert}
Suppose that Assumptions~\ref{ass:frozen-map} and~\ref{assump:hap_calibration} hold, that $Z$ is robust positively invariant, and that \eqref{eq:haa_ocp_tube} is feasible at the current state $x_k$. Then applying the input $u_k=\bar u_{0|k}^*+\kappa(x_k,\bar x_{0|k}^*)$ ensures that, for any admissible disturbance $w_k\in\mathbf W$, the current control input and the next system state satisfy $u_k\in\mathcal U$ and $x_{k+1}\in\mathcal X$. Moreover, under the current perception belief $p_k$, the collision probability satisfies $\sup_{w_k\in\mathbf W}\mathbb P_k\big(x_{k+1}(w_k)\in\mathsf O\big)\leq\varepsilon$, where $x_{k+1}(w_k)$ denotes the successor state corresponding to the disturbance realization $w_k$.
\end{theorem}
\begin{IEEEproof}
Tube consistency and the invariance of $Z$ give $x_{k+1}(w_k)\in\bar x^*_{1|k}\oplus Z$ for every $w_k\in\mathbf W$. Tightening therefore yields $x_{k+1}\in\mathcal X$ and $u_k\in\mathcal U$. For each disturbance, symmetry of $Z$ implies the event inclusion
\[
\{x_{k+1}(w_k)\in\mathsf O\}
\subseteq\{\bar x^*_{1|k}\in\bar{\mathsf O}\}
\subseteq\{\exists i:\bar x^*_{i|k}\in\bar{\mathsf O}\}.
\]
The last event has probability at most $\varepsilon$ by feasibility in \eqref{eq:haa_ocp_tube}. Taking the supremum over disturbances gives the stated bound.
\end{IEEEproof}

Therefore, the feasibility of \eqref{eq:haa_ocp_tube} provides a one-step safety certificate under bounded dynamics disturbance and perception uncertainty. Section~\ref{sec:decision_logic} extends this certificate to closed-loop operation across belief updates.

\begin{remark}[Extension to dynamic obstacles]\label{rem:dynamic_obstacles}

Extending the horizon-wide chance constraint and the closed-loop guarantees to dynamic obstacles requires either a joint predictive model over the future obstacle trajectory or a conservative bounded-motion construction, and is left for future work.
\end{remark}

\section{Safety Monitor and Decision Logic}\label{sec:decision_logic}
\begin{figure}[t]
\centering
\includegraphics[width=\columnwidth]{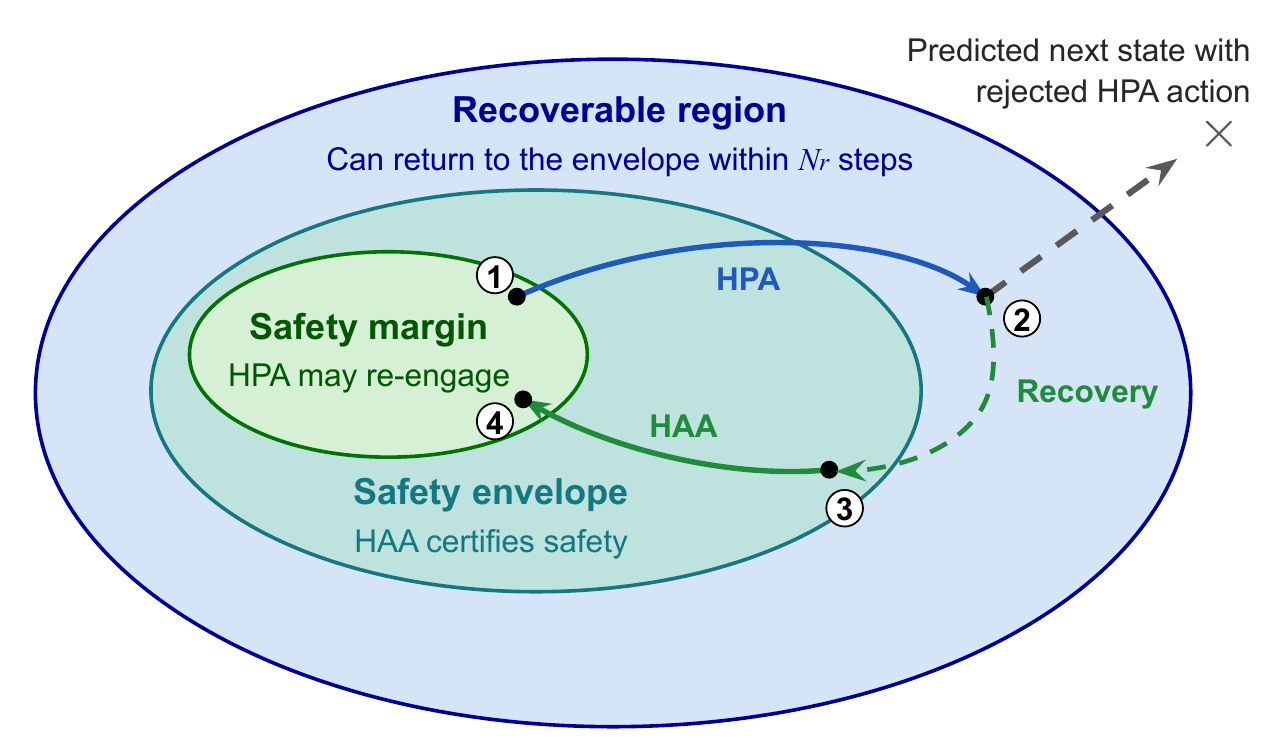}
\caption{\space Sets evaluated by the DeSimplex safety monitor under the current belief. (1) A proposed HPA action is accepted if the next state remains in the recoverable region, so HPA may operate outside the safety envelope. (2) A proposed HPA action is rejected if the next state could leave the recoverable region. The recovery policy then steers the system back into the safety envelope. (3) Inside the safety envelope, HAA takes over. (4) Once the state is inside the safety-margin set, HPA is re-engaged if its proposed action is accepted.}
\label{fig:sets}
\end{figure}

The feasibility certificate in Theorem~\ref{thm:safety_cert} identifies states from which HAA can immediately provide certified control. DeSimplex additionally determines when HPA may operate beyond this envelope, how HAA feasibility can be recovered when intervention is required, and when HPA may resume. We express these decisions through three regions, illustrated in Fig.~\ref{fig:sets}: the \emph{safety envelope}, containing the states from which the HAA OCP \eqref{eq:haa_ocp_tube} is feasible; the \emph{recoverable region}, where HPA may operate because the system can return to the safety envelope in finitely many steps; and the \emph{safety-margin set}, a subset of the safety envelope whose states are deep enough inside the certified region for HPA to resume.

\subsection{Certification Regions}
\label{sec:certification_regions}
\subsubsection{Safety envelope}
For a belief $p$, the safety envelope contains the actual states from which HAA can immediately provide certified control
\begin{equation}\label{eq:haa_safety_envelope}
    S_{\mathrm{HAA}}(p)=\{x\in\mathcal X:\
    \eqref{eq:haa_ocp_tube}\text{ is feasible for }(x,p)\}.
\end{equation}
Membership implies the one-step guarantee of Theorem~\ref{thm:safety_cert}.

\subsubsection{Recoverable region}
A state may not belong to the safety envelope while still being safely recoverable. To capture this notion, we define the recoverable region as the set of states from which the system can be robustly driven into the safety envelope within a finite number of steps of control while satisfying step-wise safety requirements. For example, recovery may decelerate a robot exceeding HAA's speed limit into an HAA-feasible state.

Starting with $\mathcal R_0(p)=S_{\mathrm{HAA}}(p)$, define
\begin{equation}\label{eq:recoverable_region_recursion}
\begin{aligned}
&\mathcal R_{i+1}(p)=\mathcal R_i(p)\cup\{x\in\mathcal X_o:\ \mathbb P_p(x\in\mathsf O)\leq\varepsilon,\\
&\quad\exists u\in\mathcal U\ \text{such that}\ f(x,u)\oplus\mathbf W\subseteq\mathcal R_i(p)\}.
\end{aligned}
\end{equation}
A state is added at level $i+1$ if it satisfies the state constraint and the risk bound, and some admissible input places the next state in $\mathcal R_i(p)$ for every admissible disturbance. Thus $S_{\mathrm{HAA}}(p)\subseteq\mathcal R_i(p)\subseteq\mathcal R_{i+1}(p)$, and $\mathcal R_{N_r}(p)$ contains the states recoverable in \emph{at most} $N_r$ steps. The \emph{recovery policy} applies such an input at every step, until the state reaches the safety envelope.

\begin{theorem}[Finite-step recovery]\label{thm:recoverable_safety_verification}
If $x\in\mathcal R_{N_r}(p)$, then there exists an integer $r\leq N_r$ such that, under the recovery policy and for all admissible disturbances, the resulting trajectory satisfies the hard constraints \eqref{eq:constraints} and the safety requirement \eqref{eq:safety_objective} at every step under the belief $p$ and reaches $S_{\mathrm{HAA}}(p)$ within $r$ steps.
\end{theorem}
\begin{IEEEproof}
Let $r$ be the lowest level with $x\in\mathcal R_r(p)$. If $r>0$, the recovery policy places the next state in $\mathcal R_{r-1}(p)$ for every admissible disturbance, by \eqref{eq:recoverable_region_recursion}. Repeating this step reaches $\mathcal R_0(p)=S_{\mathrm{HAA}}(p)$ within $r$ steps. Every state in $\mathcal R_i(p)$ lies in $\mathcal X_o$ and satisfies the risk bound, by \eqref{eq:recoverable_region_recursion} for $i>0$ and by feasibility of \eqref{eq:haa_ocp_tube} for $i=0$, and each applied input belongs to $\mathcal U$.
\end{IEEEproof}

\subsubsection{Safety-margin set}
The safety-margin set captures states that are not only inside the safety envelope, but remain inside it after a finite number $N_m$ of arbitrary admissible inputs. It is used to certify that the system is sufficiently deep inside the safety envelope, so that the state remains safe even after a few unsafe HPA actions. For an integer $N_m\geq1$, define
\begin{equation}\label{eq:safety_margin_set}
\begin{aligned}
&M_{N_m}(p)=\{x\in S_{\mathrm{HAA}}(p):\\
&\quad\forall u_{0:N_m-1}\in\mathcal U^{N_m},\
\forall w_{0:N_m-1}\in\mathbf W^{N_m},\\
&\quad x_0=x,\quad x_{i+1}=f(x_i,u_i)+w_i,\\
&\quad x_i\in S_{\mathrm{HAA}}(p),\quad i=1,\ldots,N_m\},
\end{aligned}
\end{equation}
where $\mathcal U^{N_m}$ and $\mathbf W^{N_m}$ denote the sets of sequences of $N_m$ admissible inputs and disturbances.

\subsection{Decision Logic and Recovery Execution}
The decision logic is summarized in Algorithm~\ref{alg:decision_logic}. At each time step, it selects between HPA and HAA based on the regions $S_{\mathrm{HAA}}(p_k)$, $\mathcal R_{N_r}(p_k)$, and $M_{N_m}(p_k)$.

When operating in HPA mode, the safety monitor applies the recoverability check to the candidate HPA action $u^{\mathrm{HPA}}$,
\begin{equation}\label{eq:hpa_acceptance}
    u^{\mathrm{HPA}}\in\mathcal U,\qquad
    f(x_k,u^{\mathrm{HPA}})\oplus\mathbf W\subseteq\mathcal R_{N_r}(p_k).
\end{equation}
If this condition holds, safety is certified via Theorem~\ref{thm:recoverable_safety_verification}, and the system continues under HPA. Otherwise, the decision logic rejects the proposed HPA action. If the current state lies outside the safety envelope, a direct switch from HPA to HAA is not possible because the HAA OCP \eqref{eq:haa_ocp_tube} is infeasible at this state. The decision logic therefore first applies the recovery policy, which drives the system into the safety envelope while satisfying the safety constraints. Once the system is in the safety envelope, HAA takes over, and feasibility of \eqref{eq:haa_ocp_tube} provides a one-step safety certificate via Theorem~\ref{thm:safety_cert}. Finally, the system switches back from HAA to HPA only when the state lies inside the safety-margin set $M_{N_m}(p_k)$ and the proposed HPA action passes the recoverability check. The safety margin guarantees a minimum HPA run after re-engagement and limits switching between HAA and HPA.

\begin{algorithm}[t]
\caption{Decision logic}
\label{alg:decision_logic}
\begin{algorithmic}[1]
\State Initialize the mode to HAA
\For{each time step $k$}
\State Observe $x_k$, obtain the belief $p_k$ and the candidate HPA action $u_k^{\mathrm{HPA}}$
\If{current mode is HPA and $u_k^{\mathrm{HPA}}$ satisfies \eqref{eq:hpa_acceptance}}
    \State Apply $u_k=u_k^{\mathrm{HPA}}$ and stay in HPA
\ElsIf{current mode is HAA, $x_k\in M_{N_m}(p_k)$, and $u_k^{\mathrm{HPA}}$ satisfies \eqref{eq:hpa_acceptance}}
    \State Apply $u_k=u_k^{\mathrm{HPA}}$ and switch to HPA
\Else
    \State Set the mode to HAA
    \If{$x_k\in S_{\mathrm{HAA}}(p_k)$}
        \State Solve the HAA OCP \eqref{eq:haa_ocp_tube} and apply its input $u_k$
    \Else
        \State Apply a recovery input $u_k$
    \EndIf
\EndIf
\EndFor
\end{algorithmic}
\end{algorithm}

\subsection{Closed-Loop Safety Guarantees}
The above results provide safety certification with respect to the current
perception belief. To extend these guarantees to closed-loop operation, we
introduce the following assumptions on belief evolution and HAA feasibility.

\begin{assumption}[Temporal consistency of recoverability]
\label{assump:recovery_levels}
A state certified as recoverable within $i$ steps under $p_k$ remains recoverable within $i$ steps under $p_{k+1}$ along every admissible observation and disturbance history, that is,
\begin{equation}\label{eq:recovery_level_preservation}
    \mathcal R_i(p_k)\subseteq\mathcal R_i(p_{k+1}),
    \qquad i=0,\ldots,N_r.
\end{equation}
\end{assumption}

\begin{remark}[Temporal consistency in practice]
This assumption is needed because the decision logic certifies the predicted next state using the current belief $p_k$, while closed-loop safety at the next time step must be evaluated under the updated belief $p_{k+1}$. At a high level, it requires that the perception update does not invalidate previously certified recoverability and excludes abrupt changes in obstacle detection that would suddenly shrink the safe region. For example, in a static environment where unobserved space is treated as occupied, new measurements can only reveal free space as the robot moves, leading to an expansion of the recoverable region. Under such conditions, the recoverable region under the updated belief naturally contains the one certified under the previous belief.
\end{remark}

\begin{assumption}[Recursive feasibility of HAA]\label{assump:haa_recursive_feasibility}
For every $x_k\in S_{\mathrm{HAA}}(p_k)$, the selected HAA input gives $x_{k+1}\in S_{\mathrm{HAA}}(p_{k+1})$ for all $w_k\in\mathbf W$.
\end{assumption}
\begin{remark}[Recursive feasibility in practice]\label{rem:haa_recursive_feasibility}
This assumption implies that once the system switches to HAA and operates under HAA, the closed-loop state remains inside the HAA safety envelope for all subsequent time steps. That is, the safety envelope is forward invariant under the HAA despite admissible disturbances and perception updates. Such a property is typically achieved by designing the MPC problem with robust constraint tightening, an ancillary feedback controller, and a suitable terminal set or terminal constraint. Standard constructions for recursive feasibility in tube-based MPC can be found in \cite{mayne2005robust}. In addition, this assumption relies on temporally consistent perception updates, so that the collision avoidance constraint does not change abruptly between consecutive time steps.
\end{remark}

\begin{proposition}[Closed-loop safety guarantee]\label{prop:desimplex_safety}
Suppose that Assumptions~\ref{ass:frozen-map}--\ref{assump:haa_recursive_feasibility} hold and that $Z$ is symmetric and robust positively invariant under $\kappa$.
Let $x_0\in\mathcal R_{N_r}(p_0)$ and $w_k\in\mathbf W$ for all $k\geq 0$.
Then Algorithm~\ref{alg:decision_logic}, with the recovery policy of Theorem~\ref{thm:recoverable_safety_verification}, preserves $x_k\in\mathcal R_{N_r}(p_k)$ and satisfies the hard constraints \eqref{eq:constraints} and the safety requirement \eqref{eq:safety_objective} at every step.
Every executed input satisfies the one-step collision-risk bound of Theorem~\ref{thm:safety_cert} under the current belief $p_k$.
Each recovery reaches the HAA safety envelope within $N_r$ steps.
\end{proposition}
\begin{IEEEproof}
We proceed by induction. The claim $x_k\in\mathcal R_{N_r}(p_k)$ holds at $k=0$ by assumption. Suppose that it holds at step $k$. \emph{Case 1 (HPA):} an accepted HPA action places $x_{k+1}$ in $\mathcal R_{N_r}(p_k)$ for every admissible disturbance, and Assumption~\ref{assump:recovery_levels} gives $x_{k+1}\in\mathcal R_{N_r}(p_{k+1})$. \emph{Case 2 (recovery):} if $i$ is the lowest level with $x_k\in\mathcal R_i(p_k)$, the recovery input places $x_{k+1}$ in $\mathcal R_{i-1}(p_k)\subseteq\mathcal R_{i-1}(p_{k+1})$, so the level decreases at every step and the state enters the safety envelope within $N_r$ steps. \emph{Case 3 (HAA):} Assumption~\ref{assump:haa_recursive_feasibility} gives $x_{k+1}\in S_{\mathrm{HAA}}(p_{k+1})\subseteq\mathcal R_{N_r}(p_{k+1})$. Hence $x_k\in\mathcal R_{N_r}(p_k)$ for all $k$. As in the proof of Theorem~\ref{thm:recoverable_safety_verification}, every state in the recoverable region satisfies the state constraint and the risk bound, which gives \eqref{eq:constraints} and \eqref{eq:safety_objective}, and every case applies an input in $\mathcal U$. The one-step bound follows from the same property of $x_{k+1}$ under $p_k$ in Cases 1 and 2, and from Theorem~\ref{thm:safety_cert} in Case 3.
\end{IEEEproof}

\begin{remark}[Loss of assurance and emergency stop]\label{remark:emergency_stop}
The guarantee in Proposition~\ref{prop:desimplex_safety} relies on temporal consistency of the perception belief and recursive feasibility of HAA. An abrupt change in the belief can invalidate a previously certified recovery plan. Even when a feasible trajectory exists, the solver may fail to find one. An emergency stop is the last resort when neither recovery nor HAA can provide a certified input.
\end{remark}

\section{Experiments}
\label{sec:experiments}
We compare DeSimplex with two standalone baselines: \emph{HPA only}, which executes
the learned policy throughout the task, and \emph{HAA only}, which executes
the uncertainty-aware autonomy stack throughout the task. In each comparison, HPA~only and DeSimplex use the same learned policy. Simulation and hardware experiments in ground navigation,
aerial navigation, and contact-rich manipulation assess safety and task performance of each method.

\emph{Shared protocol.} Methods are evaluated on matched scenarios
with the same obstacle layouts, starts, and goals. Simulation violations are evaluated
against true geometry. Hardware violations are physical contacts for TurtleBot and
Push--T, and external safety interventions for the quadrotor, counted as collision
outcomes. Timeouts also count as
task failures. The decision logic of Section~\ref{sec:decision_logic} requires online checks of the HAA safety envelope, recoverable region, and safety-margin set. Computing these sets exactly is intractable in real time for general nonlinear systems. We therefore approximate them in a data-driven manner, using nominal rollouts and HAA feasibility checks with empirically calibrated safety margins. For real-time planning, HAA approximates the OCP in \eqref{eq:haa_ocp_tube} using sampling-based methods, such as model predictive path integral (MPPI) control~\cite{williams2017model}. Platform-specific thresholds and implementations are given below.

\emph{Metrics.} Success rate (SR) is the fraction of trials completing the task without
a violation. Collision rate (CR) counts trials with external-obstacle contact or, on
quadrotor hardware, an external safety intervention (Vicon-based stop or pilot takeover).
Timeout rate (TR) counts failures terminated by the time or control-step limit.
For TurtleBot, we report the emergency-stop rate (ESR) separately from CR and TR.
If the active HAA planner found no feasible trajectory, we ended the
evaluation at that instant and counted an emergency stop.
All rates use the total trial count as the
denominator. Completion time uses each method's successful trials, so its averages can involve
different subsets. To compare efficiency while accounting for failures, we report
a variant of success weighted by completion time
(SCT)~\cite{yokoyama2021sct,cui2022coopernaut}:
\begin{equation}
\mathrm{SCT}_j=
\begin{cases}
T_j^\star/\max(T_j,T_j^\star),&S_j=1,\\
0,&S_j=0,
\end{cases}
\label{eq:sct}
\end{equation}
where $S_j$ indicates success and $T_j^\star$ is the fastest successful time among the
compared methods on scenario $j$. The success-weighted time-ratio form follows
\cite{yokoyama2021sct}, but our empirical reference differs from its dynamics-aware
minimum-time reference and the expert completion time used in~\cite{cui2022coopernaut}.
Thus our SCT depends on the comparison set and does not measure proximity to a known
time optimum. If no method succeeds on a scenario, all methods receive a score of zero.
We average $\mathrm{SCT}_j$ over all trials, including failures.

\subsection{TurtleBot Navigation}
\label{sec:mobile}
\subsubsection{Task and Safety Specification}
\begin{figure*}[t]
\centering
\includegraphics[width=\textwidth]{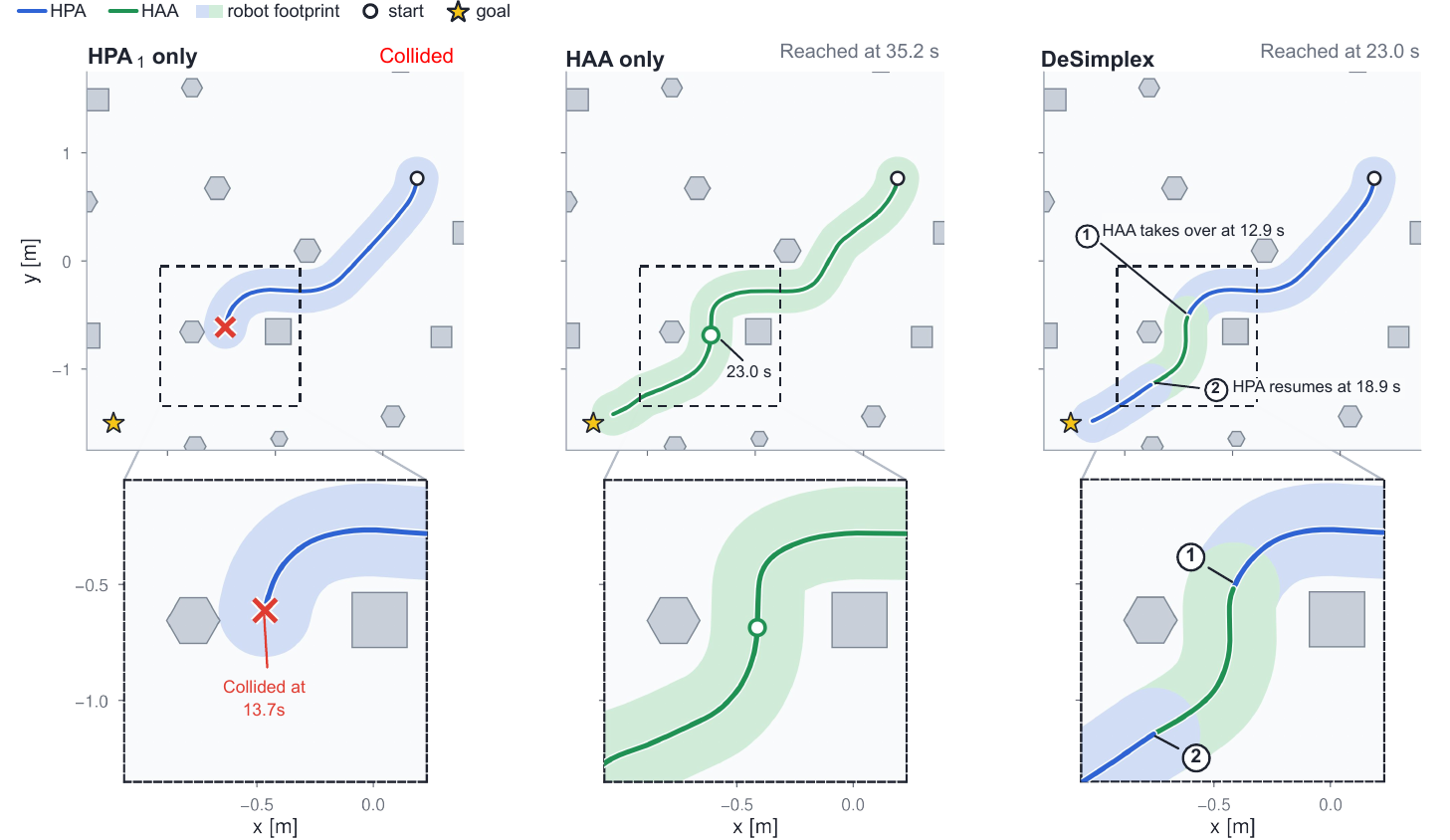}
\caption{\space TurtleBot navigation in simulation. With HPA$_1$~only, the robot
collided in the narrow passage at $13.7$~s. Under DeSimplex$_1$, HAA
guided it through the passage. The green circle marks the robot's
position with HAA~only when DeSimplex$_1$ reached the goal at $23.0$~s.}
\label{fig:comparison_sim}
\par\medskip
\includegraphics[width=\textwidth]{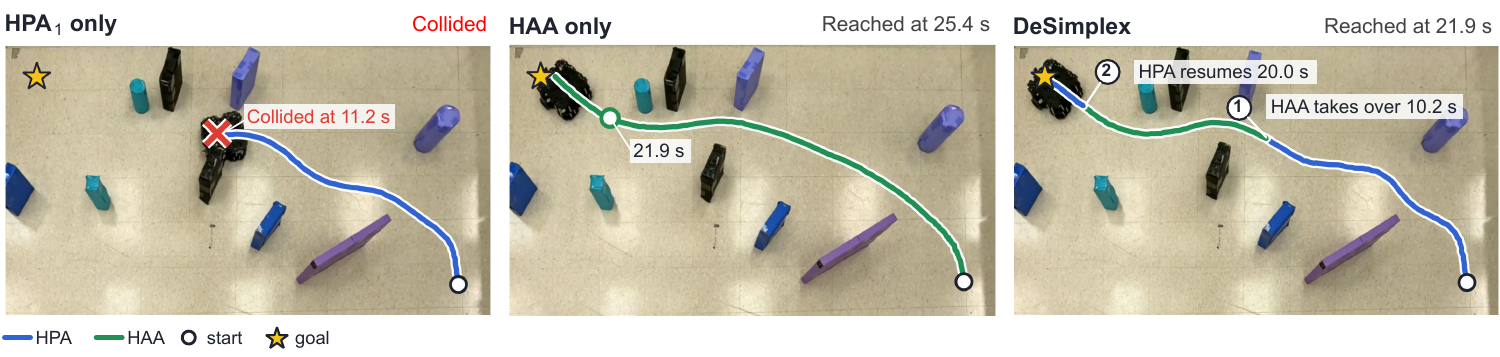}
\caption{\space TurtleBot navigation on hardware. With HPA$_1$~only, the robot
struck an obstacle at $11.2$~s. Under DeSimplex$_1$, HAA steered the
robot past the obstacle and HPA$_1$ resumed control at $20.0$~s.
The video tracks end near the goal at $21.9$~s with DeSimplex$_1$ and
$25.4$~s with HAA~only. The green circle marks the robot's position
in the HAA~only trial at $21.9$~s.}
\label{fig:comparison_real}\label{fig:turtlebot_main}
\end{figure*}

A differential-drive TurtleBot3~\cite{amsters2019turtlebot} uses
2-D LiDAR to navigate among randomly placed obstacles
(Figs.~\ref{fig:comparison_sim} and~\ref{fig:comparison_real}). We modeled the
robot as a disk of radius $0.20$~m. Success required coming
within $0.20$~m of the goal in at most $90$~s without a collision.

The state $x=(p_x,p_y,\theta,v,\omega)$ comprises position
$p=(p_x,p_y)^\top$, heading $\theta$, and linear and angular
velocities $(v,\omega)$. The planner selects accelerations
$u=(a,\alpha)$. With $\Delta t=0.1$~s, the nominal dynamics are
\begin{equation}
\begin{aligned}
p_{k+1}&=p_k+\Delta t\,v_k(\cos\theta_k,\sin\theta_k)^\top,\\
\theta_{k+1}&=\theta_k+\Delta t\,\omega_k,\\
(v_{k+1},\omega_{k+1})&=(v_k,\omega_k)+\Delta t(a_k,\alpha_k).
\end{aligned}
\label{eq:nominal_dynamics_TurtleBot}
\end{equation}
We set the hardware limit on forward speed to $0.20$~m/s.

\subsubsection{High-Assurance Autonomy}
HAA plans on an occupancy grid and limits forward speed to
$0.15$~m/s.

\emph{Perception and mapping.}
In simulation, HAA used the true robot state and $20$-Hz LiDAR
scans with a $1$-m range. We modeled noisy, short, missed, and random
returns following~\cite[Sec.~6.3]{thrun2005probabilistic}. An inverse
sensor model updated the log odds of occupancy in $0.02$-m cells.
To approximate the chance constraint in \eqref{eq:haa_ocp_tube},
we marked cells with occupancy probability of at least $1\%$ as
occupied. On hardware, Cartographer SLAM~\cite{hess2016realtime}
provided the TurtleBot3 Waffle Pi with a map and state estimate.

\emph{Motion planning.}
We tightened velocity and acceleration limits and inflated occupied
cells by $0.22$~m to account for wheel slip and actuator delay.
At $10$~Hz, MPPI evaluates $1{,}000$ acceleration sequences over
$N=40$ steps using \eqref{eq:nominal_dynamics_TurtleBot}. It rejects
trajectories that violate the limits or intersect inflated obstacles.
If none remain, planning fails. The simulation cost was
\[
C=10\sum_{i=0}^N\|\bar p_{i|k}-g\|_2
+100\|\bar p_{N|k}-g\|_2+3n_{\mathrm{near}},
\]
where $g$ is the goal and $n_{\mathrm{near}}$ counts the predicted
positions $\bar p_{i|k}$ within $0.05$~m of the inflated obstacles.

\emph{Control.}
A Kanayama controller~\cite{kanayama1990stable} tracks the plan at
$50$~Hz. With velocity-error feedback, its commands are
\begin{equation}
\begin{aligned}
v_{\mathrm{cmd}}={}&v_r\cos\theta_e+K_xx_e+K_v(v_r-v),\\
\omega_{\mathrm{cmd}}={}&\omega_r+v_rK_yy_e+v_rK_\theta\sin\theta_e\\
&+K_\omega(\omega_r-\omega).
\end{aligned}
\label{eq:Kanayama}
\end{equation}
Here $(x_e,y_e,\theta_e)$ is the pose error in the robot frame and
$(v_r,\omega_r)$ are the reference velocities. In simulation, we
also used integral feedback on longitudinal and heading errors.
We used different tracking gains for HAA~only, DeSimplex$_1$, and DeSimplex$_2$.

\subsubsection{High-Performance Autonomy}
We trained two policies by imitation learning from $1{,}000$ HAA
demonstrations in simulation. DeSimplex$_i$ uses HPA$_i$.

\emph{Reactive policy (HPA$_1$).}
An MLP maps $360$ LiDAR ranges, $(v,\omega)$, and the goal position
in the robot frame directly to $(v_{\mathrm{cmd}},\omega_{\mathrm{cmd}})$.
Its three hidden layers have $256$, $128$, and $64$ units. For
hardware, we trained a separate reactive policy on $100$ teleoperated
episodes.

\emph{Trajectory prediction policy (HPA$_2$).}
An MLP combines $64$ features from a 1-D LiDAR CNN with the relative
goal position and $(v,\omega)$ at the current and ten preceding steps.
A two-layer Transformer with four heads per layer predicts $20$
poses in the robot frame at $0.1$-s intervals. The controller in
\eqref{eq:Kanayama} tracks this trajectory. We trained HPA$_2$ with
a prediction loss and a smoothness penalty, selecting the checkpoint
with the lowest mean displacement error on the validation set.

\subsubsection{Runtime Switching Logic}
At $10$~Hz, the monitor predicts the next state under HPA. For
HPA$_1$, it applies the acceleration limits to the requested velocity
changes and propagates \eqref{eq:nominal_dynamics_TurtleBot}. For
HPA$_2$, it uses the first predicted state. From that state, the
monitor simulates $N_r=3$ braking steps and accepts the proposal
if MPPI finds a feasible HAA plan from the endpoint. This allows
HPA to exceed the HAA speed limit when braking can restore feasibility. The robot brakes for two steps after a rejection.
HAA then replans without waiting for a full stop. HPA may resume
only if HAA finds a feasible plan and the robot would remain within
HAA's nominal speed limit after $N_m=1$ step at maximum acceleration.

\begin{table}[t]
\centering
\caption{TurtleBot main results: $70$ simulation and $20$ hardware trials per method,
with separately trained HPA$_1$ policies.
The simulation SCT reference includes all five methods across this table and
Table~\ref{tab:turtlebot_ablation}, while hardware uses the three methods shown.}
\label{tab:turtlebot_results}\label{tab:turtlebot_main}
\setlength{\tabcolsep}{1.75pt}
\begin{tabular}{@{}lcccccc@{}}\toprule
Method & SR (\%) $\uparrow$ & CR (\%) $\downarrow$ & TR (\%) $\downarrow$ & ESR (\%) $\downarrow$ & Time (s) $\downarrow$ & SCT $\uparrow$ \\\midrule
\multicolumn{7}{c}{Simulation: $70$ trials per method}\\\cmidrule(lr){1-7}
HPA$_1$ only & $87.1$ & $12.9$ & $0.0$ & $0.0$ & $22.3$ & $\underline{0.87}$\\
HAA only & $100.0$ & $0.0$ & $0.0$ & $0.0$ & $37.9$ & $0.60$\\
DeSimplex$_1$ & $95.7$ & $0.0$ & $0.0$ & $4.3$ & $24.1$ & $\mathbf{0.91}$\\\midrule
\multicolumn{7}{c}{Hardware: $20$ trials per method}\\\cmidrule(lr){1-7}
HPA$_1$ only & $70.0$ & $30.0$ & $0.0$ & $0.0$ & $19.2$ & $0.69$\\
HAA only & $100.0$ & $0.0$ & $0.0$ & $0.0$ & $27.1$ & $\underline{0.76}$\\
DeSimplex$_1$ & $95.0$ & $0.0$ & $0.0$ & $5.0$ & $23.1$ & $\mathbf{0.86}$\\\bottomrule
\end{tabular}
\end{table}

\begin{figure}[t]
\centering
\includegraphics[width=\columnwidth]{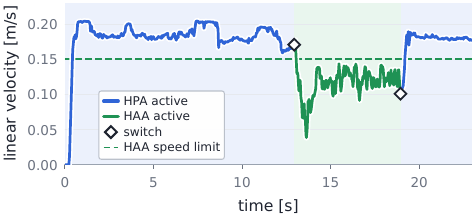}
\caption{\space TurtleBot forward speed in the DeSimplex$_1$ run shown in
Fig.~\ref{fig:comparison_sim}. The monitor intervened at $12.9$~s
(first diamond), while the robot was still traveling above the HAA
speed limit of $0.15$~m/s (dashed line). HPA$_1$ resumed control at
$18.9$~s (second diamond).}
\label{fig:velocity_history}
\end{figure}

\subsubsection{Results}
\label{sec:turtlebot_main}
\textbf{Simulation.} We tested all five methods in Gazebo~\cite{koenig2004design}
on the same $70$ layouts, each with $16$ randomly placed obstacles
and a collision-free starting pose. The goal was fixed across layouts.

With HPA$_1$~only, the robot completed $61$ trials and collided in nine
(Table~\ref{tab:turtlebot_results}). DeSimplex$_1$ completed $67$ trials,
including all nine scenarios in which HPA$_1$~only collided.
The three emergency stops with DeSimplex$_1$ occurred in scenarios
that HPA$_1$~only completed. HAA~only completed all $70$ trials.
On successful trials, mean completion time was $24.1$~s with
DeSimplex$_1$ and $37.9$~s with HAA~only, a $36\%$ reduction.
The representative trajectories in Fig.~\ref{fig:comparison_sim} show how switching
concentrates conservative control near obstacles: DeSimplex$_1$ uses HAA through
the narrow passage and resumes the reactive HPA$_1$ after clearing it. The velocity profile of the same run is shown in Fig.~\ref{fig:velocity_history}.

\textbf{Hardware.} Across $20$ randomized layouts
and goals, DeSimplex$_1$ achieved a success rate of $95.0\%$, compared
with $70.0\%$ for HPA$_1$~only. DeSimplex$_1$ recorded no collisions
and achieved the highest SCT. Its mean completion time on successful
trials was $15\%$ shorter than that of HAA~only.
In Fig.~\ref{fig:comparison_real},
HPA$_1$ only contacts an obstacle, while HAA only and DeSimplex$_1$ reach the goal region.
DeSimplex$_1$ uses HAA through the critical region and returns to HPA$_1$ once
clearance is restored.

In one hardware trial of DeSimplex, HPA$_1$ guided the robot into a concave obstacle region,
where perception noise produced inconsistent occupancy estimates. The HAA planner
could not find a feasible trajectory, triggering an emergency stop. This highlights that the runtime safety guarantees of DeSimplex depend on the consistency of the high-assurance perception module. In practice, this issue can be mitigated by improving occupancy grid filtering and sensor noise modeling.

\subsubsection{Comparison Across Policies}
\label{sec:turtlebot_policy_ablation}
We evaluated the trajectory prediction policy HPA$_2$ on the same $70$
layouts (Table~\ref{tab:turtlebot_ablation}).

\begin{table}[t]
\centering
\caption{TurtleBot simulation results with the trajectory prediction policy
HPA$_2$ ($70$ trials per method). SCT uses the same five-method
reference as Table~\ref{tab:turtlebot_main}.}
\label{tab:turtlebot_ablation}
\setlength{\tabcolsep}{1.75pt}
\begin{tabular}{@{}lcccccc@{}}\toprule
Method & SR (\%) $\uparrow$ & CR (\%) $\downarrow$ & TR (\%) $\downarrow$ & ESR (\%) $\downarrow$ & Time (s) $\downarrow$ & SCT $\uparrow$ \\\midrule
HPA$_2$ only & $60.0$ & $40.0$ & $0.0$ & $0.0$ & $26.6$ & $0.51$\\
DeSimplex$_2$ & $92.9$ & $0.0$ & $1.4$ & $5.7$ & $29.6$ & $\mathbf{0.73}$\\\bottomrule
\end{tabular}
\end{table}
With HPA$_2$~only, the robot completed $42$ trials and collided in the
other $28$. DeSimplex$_2$ completed $65$ trials, including $26$ of
the $28$ scenarios in which HPA$_2$~only collided. Four trials ended
in emergency stops and one timed out. On successful trials,
DeSimplex$_2$ took $29.6$~s on average, $22\%$ less than HAA~only.

When both methods reached the goal, HPA~only was faster on average
with either policy. DeSimplex completed more trials and achieved a
higher SCT than HPA~only with the reactive policy ($0.91$ vs.\ $0.87$)
and the trajectory prediction policy ($0.73$ vs.\ $0.51$).

\subsection{Quadrotor Navigation}
\label{sec:quadrotor}
\subsubsection{Task and Safety Specification}
\label{sec:quadrotor_dynamics}
\begin{figure*}[t]
\centering
\includegraphics[width=\textwidth]{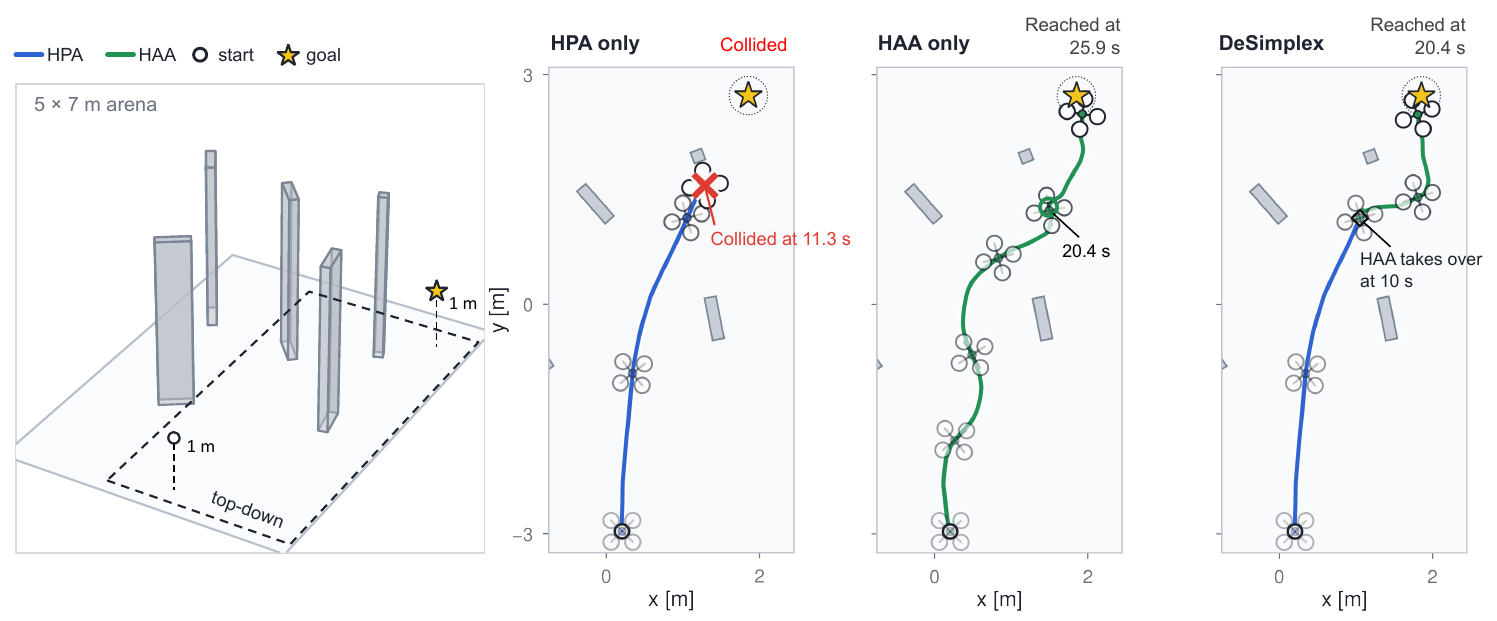}
\caption{\space Quadrotor navigation in simulation. With HPA~only, the quadrotor
struck a pillar at $11.3$~s. Under DeSimplex, HAA took over at $10.0$~s
and guided the quadrotor to the goal at $20.4$~s. The green circle
marks the quadrotor's position at $20.4$~s in the HAA~only flight,
which ended at $25.9$~s.}
\label{fig:quad_comparison_sim}
\par\medskip
\subfloat[Flight trajectories]{\includegraphics[width=0.7662\textwidth]{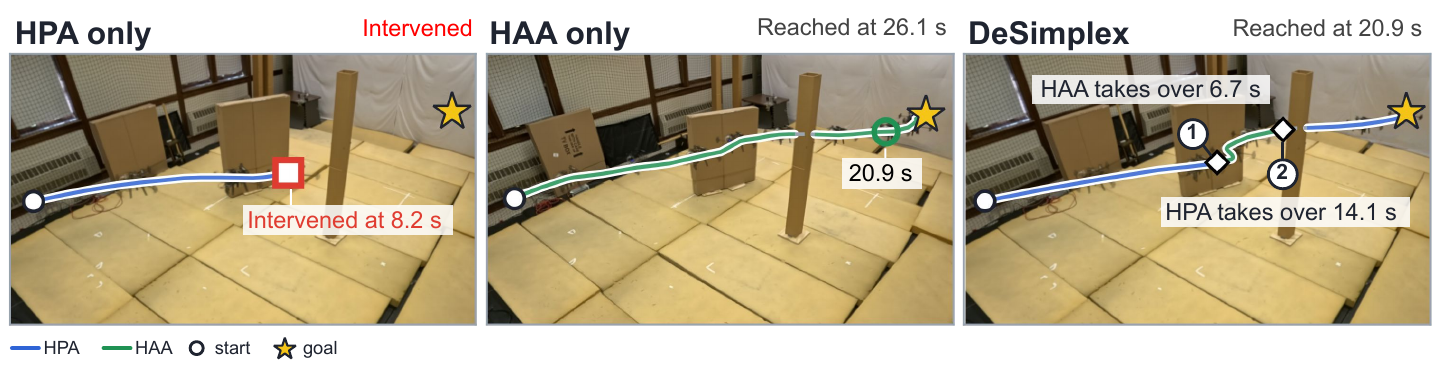}}\subfloat[Final occupancy grid]{\raisebox{0.0188\textwidth}{\includegraphics[width=0.2318\textwidth]{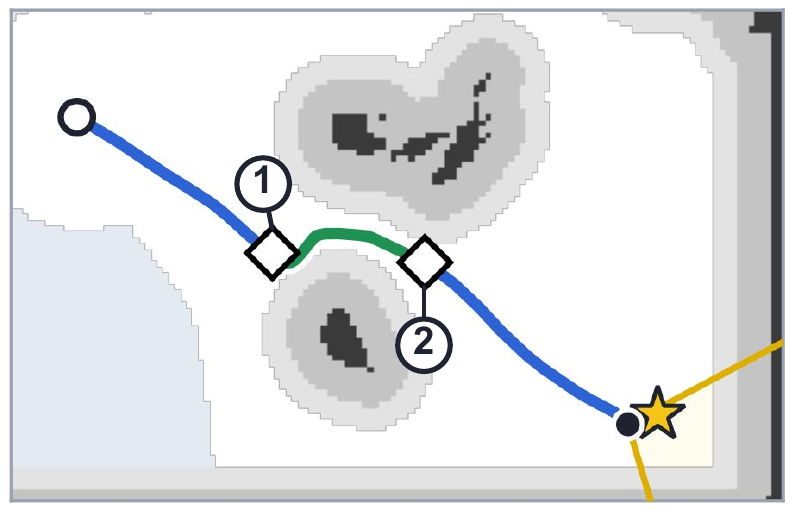}}}
\caption{\space Quadrotor navigation on hardware. (a)~An external safety
intervention ended the flight with HPA~only at $8.2$~s. DeSimplex and
HAA~only reached the goal at $20.9$ and $26.1$~s, respectively.
(b)~Black cells denote occupied space in the final map, and gray shading
indicates obstacle inflation. Diamonds 1 and 2 mark the switches to HAA
and back to HPA, respectively. Yellow lines indicate the camera's final
field of view.}
\label{fig:quad_real_comparison}
\end{figure*}

A quadrotor uses stereo depth to navigate a cluttered room at an
altitude of $1$~m (Figs.~\ref{fig:quad_comparison_sim} and~\ref{fig:quad_real_comparison}).
In both HPA and HAA, the planner generates a reference for horizontal
motion and yaw, and the flight controller tracks it. Both stacks use
the same tracking law.

A flight succeeded if the quadrotor reached the goal region within
$120$~s at a speed of at most $0.15$~m/s without a safety violation.
The goal radius was $0.25$~m in simulation and $0.30$~m on hardware.
In simulation, a collision occurred if an obstacle intersected the
quadrotor's horizontal footprint, a disk of radius $r_Q=0.31$~m.
On hardware, a Vicon-based stop or pilot takeover counted as a violation.

The state $x=(p,v,R,\Omega)$ comprises position and velocity
$p,v\in\mathbb R^3$, attitude $R\in SO(3)$, and body angular velocity
$\Omega\in\mathbb R^3$. The input $u=(f,M)$ consists of total thrust
and body moment. With time step $h$, the nominal rigid-body dynamics are
\begin{equation}
\begin{aligned}
p_{k+1}&=p_k+h v_k,\\
v_{k+1}&=v_k+h\big(-ge_3+\tfrac{f_k}{m}R_ke_3\big),\\
R_{k+1}&=R_k\exp(h\hat\Omega_k),\\
\Omega_{k+1}&=\Omega_k+hJ^{-1}(M_k-\Omega_k\times J\Omega_k),
\end{aligned}
\label{eq:quad_discrete_dynamics}
\end{equation}
where $m$ and $J$ are the mass and inertia matrix, $g$ is gravitational
acceleration, $e_3=(0,0,1)^\top$, and $\hat\Omega y=\Omega\times y$.
Our RotorPy simulations~\cite{folk2023rotorpy} included rotor lag,
aerodynamic drag, translational lift, wind, and errors in the
controller's mass and inertia estimates.

At fixed altitude, both stacks use the planar state
$\bar\xi=(\bar p,\bar v,\bar\psi,\bar\omega)$ and input
$\bar\nu=(\bar a,\bar\alpha)$ to generate their references.
Here $\bar p,\bar v,\bar a\in\mathbb R^2$ denote horizontal position,
velocity, and acceleration, and $\bar\psi,\bar\omega,\bar\alpha$ denote
yaw, yaw rate, and yaw acceleration. With $\Delta t=0.1$~s, the nominal
planning model is
\begin{equation}
\begin{aligned}
\bar p_{i+1|k}&=\bar p_{i|k}+\Delta t\bar v_{i|k}
                  +\tfrac12\Delta t^2\bar a_{i|k},\\
\bar v_{i+1|k}&=\bar v_{i|k}+\Delta t\bar a_{i|k},\\
\bar\psi_{i+1|k}&=\operatorname{wrap}(\bar\psi_{i|k}
              +\Delta t\bar\omega_{i|k}+\tfrac12\Delta t^2\bar\alpha_{i|k}),\\
\bar\omega_{i+1|k}&=\bar\omega_{i|k}+\Delta t\bar\alpha_{i|k}.
\end{aligned}
\label{eq:quad_planar_dynamics}
\end{equation}
Here $\operatorname{wrap}(\theta)=\operatorname{atan2}(\sin\theta,\cos\theta)$
returns the principal angle in radians.
The flight envelope limits horizontal speed to $0.50$~m/s and yaw
rate to $0.52$~rad/s. It also bounds horizontal acceleration, yaw
acceleration, jerk, and tilt.

\subsubsection{High-Assurance Autonomy}
\label{sec:quadrotor_haa}
HAA plans a path through observed free space and limits horizontal
speed to $0.35$~m/s.

\emph{Perception and uncertainty calibration.}
In simulation, the planner used the true vehicle state and $15$-Hz
depth images with range-dependent disparity noise and geometric
occlusion. We modeled the ANT-X ROG-X~\cite{antx_website} as a quadrotor
in simulation. The aircraft had four coaxial rotor pairs and carried
a ZED~2i stereo camera and a Jetson Xavier NX. The onboard planner
used the PX4 state estimate, which incorporates visual-inertial odometry.

In both settings, HAA updates a world-fixed occupancy grid at
$10$~Hz. For each $0.05$-m cell, Andert's inverse sensor
model~\cite{andert2009drawing} updates the log odds of occupancy
using valid depth rays near the flight altitude. HAA holds the map
fixed during each solve. Cells with occupancy probability above
$0.5$ form $\widehat{\mathcal O}_k$ and
unobserved cells form $\mathcal O_k^{\mathrm{unk}}$. The planned path
must avoid the inflated set
\begin{equation}
\begin{aligned}
\mathcal O_k^{\mathrm{HAA}}={}&
(\widehat{\mathcal O}_k\oplus\mathbb B_2(d_{\mathrm{safe}}^Q))
\cup(\mathcal O_k^{\mathrm{unk}}\oplus\mathbb B_2(r_Q)),\\
d_{\mathrm{safe}}^Q={}&r_Q+r_{\mathrm{perc}}+r_{\mathrm{track}}.
\end{aligned}
\label{eq:quad_effective_radius}
\end{equation}
Here $\mathbb B_2(r)$ is a disk of radius $r$. We set the tracking
margin $r_{\mathrm{track}}$ to $0.05$~m in both settings. The perception
margin $r_{\mathrm{perc}}$ was $0.10$~m in simulation and $0.15$~m on
hardware, near the $99$th and $95$th percentiles of the respective
depth errors. We thus inflated occupied cells by $0.46$ and $0.51$~m,
respectively, and unobserved cells by $r_Q$ in both settings.

\emph{Flight planning.}
HAA tightens the reference limits to reserve control authority for
tracking. At each update, MPPI evaluates $192$ input sequences over
$N=60$ steps ($6$~s) using \eqref{eq:quad_planar_dynamics}. The cost
of a nominal input sequence $\bar U_k$ is
\begin{equation}
\begin{aligned}
J(\bar U_k)={}&w_g\sum_{i=0}^{N-1}d_{i|k}+w_Td_{N|k}
+w_v\|\bar v_{N|k}\|_2^2\\
&+\sum_{i=0}^{N}\left(w_o[d_{\mathrm{inf}}-c_{i|k}]_+^2
+w_\psi e_{\psi,i|k}^2\right)\\
&+\sum_{i=0}^{N-1}\Delta\bar\nu_{i|k}^{\top}R_{\Delta\nu}\Delta\bar\nu_{i|k}
+w_F\Phi(\bar p_{N|k},g),
\end{aligned}
\label{eq:quad_haa_cost}
\end{equation}
where $d_{i|k}$ is the geodesic distance to the goal $g$ on the grid
and $\Delta\bar\nu_{i|k}=\bar\nu_{i|k}-\bar\nu_{i-1|k}$ is the change
in input. The map clearance $c_{i|k}$ accounts for both occupied and
unobserved cells. The cost penalizes clearances below $d_{\mathrm{inf}}=0.60$~m.

To keep the goal in view, HAA penalizes deviations from the goal
bearing $\beta_{i|k}$ beyond $\theta_v=40^\circ$. We use
\mbox{$e_{\psi,i|k}=[|\operatorname{wrap}(\bar\psi_{i|k}-\beta_{i|k})|-\theta_v]_+$}
with $[z]_+=\max(z,0)$. The frontier term $\Phi$, inspired by
PA-MPPI~\cite{zhai2026pa}, evaluates the segment from the terminal
position to the goal. In both simulation and hardware experiments,
we used the weights
$(w_g,w_T,w_v,w_o,w_\psi,w_F)=(1,10,2,20,0.1,5)$ and
$R_{\Delta\nu}=\operatorname{diag}(1,1,0.2)$.

HAA checks the path against $\mathcal O_k^{\mathrm{HAA}}$ at and
between prediction nodes, reducing the MPPI update if necessary.
If no update passes, HAA tests samples in order of increasing cost,
then the remainder of the previous plan, and finally a braking
trajectory. HAA reports failure only if none passes.

\emph{Control.}
The planar trajectory defines a flat-output reference
$\sigma_d=(p_{x,d},p_{y,d},1,\psi_d)$ with zero vertical velocity and
acceleration. We interpolate velocity and acceleration between nodes
and yaw along the shorter arc. In simulation, a geometric
controller~\cite{lee2010geometric} tracks the reference at $100$~Hz.
It combines the feedforward acceleration with position and velocity
feedback to compute the desired force
\begin{equation}
F_d=\hat m\big(-K_p(p-p_d)-K_v(v-\dot p_d)+\ddot p_d+ge_3\big),
\label{eq:quad_geometric_force}
\end{equation}
where $K_p=\operatorname{diag}(6.5,6.5,15)$ and
$K_v=\operatorname{diag}(4,4,9)$. The controller's mass estimate
$\hat m$ differed from the simulated mass of $3.134$~kg by up to $5\%$.
The desired force $F_d$ and yaw $\psi_d$ determine the desired
attitude. The controller then computes the thrust $f$ and body
moment $M$ in \eqref{eq:quad_discrete_dynamics}. On hardware, PX4
tracks the reference via offboard setpoints.

\subsubsection{High-Performance Autonomy}
\label{sec:quadrotor_hpa}
HPA converts stereo depth into a scan of $512$ normalized ranges
and a binary validity mask. A 1-D CNN maps this $2\times512$ input
to $160$ features. It uses an initial convolution, three depthwise
separable blocks with $32$, $64$, and $96$ output channels, a pointwise
convolution, and adaptive average pooling.

We append eight values encoding horizontal
velocity and goal direction in the body frame, angular rate about the
body $z$-axis, goal distance, and the sine and cosine of yaw.
An MLP with two ReLU hidden layers of $256$ and $128$ units maps the
$168$ inputs to $30$ outputs.

At a nominal $1$~Hz, the policy outputs a $10\times3$ array of
commands $(a_x^b,a_y^b,\alpha)$, one per $0.1$-s interval.
HPA rotates the horizontal accelerations into the world frame and uses
\eqref{eq:quad_planar_dynamics} to generate a $1$-s reference within
the full flight envelope.

We trained separate CNN--MLP policies by imitation learning.
For training and validation, we used $121$ teleoperated episodes
for simulation and $149$ recorded flights for hardware. The simulation
episodes were disjoint from the test scenarios.

\subsubsection{Runtime Switching Logic}
\label{sec:quadrotor_switching}
HAA and the monitor run at $10$~Hz in simulation and about $10$~Hz
onboard. At each update, the monitor checks the next HPA command
and the swept path of the current HPA reference. It tests
recoverability at the predicted next state and at the end of the
reference. From each state, a nominal
braking maneuver must reach an HAA-feasible state within $N_r=2$
steps while satisfying the input and path constraints.

After a rejection, HAA replans immediately if feasible. Otherwise,
the quadrotor first executes the recovery maneuver. HPA may resume
only if HAA is feasible, the proposed action passes the checks, and
the initial HPA reference segment meets a clearance threshold. This
threshold includes the distance traveled at the HPA speed limit over
$N_m=3$ steps.

DeSimplex joins the two references smoothly if the transition satisfies
the path and input constraints. If either check fails, DeSimplex
switches directly to the recovery or HAA reference when leaving
HPA. When returning to HPA, it postpones the switch. During a smooth
transition, the monitor rechecks the remaining path and the current
state's recoverability at each step.

\begin{table}[t]
\centering
\caption{Quadrotor main results: $30$ simulation and $20$ hardware trials per method,
with separately trained HPA policies. SCT uses the three methods shown.}
\label{tab:quad_results}
\setlength{\tabcolsep}{4pt}
\begin{tabular}{@{}lccccc@{}}\toprule
Method & SR (\%) $\uparrow$ & CR (\%) $\downarrow$ & TR (\%) $\downarrow$ & Time (s) $\downarrow$ & SCT $\uparrow$ \\\midrule
\multicolumn{6}{c}{Simulation: $30$ trials per method} \\ \cmidrule(lr){1-6}
HPA only & $83.3$ & $16.7$ & $0.0$ & $15.4$ & $\underline{0.83}$\\
HAA only & $100.0$ & $0.0$ & $0.0$ & $30.0$ & $0.62$\\
DeSimplex & $100.0$ & $0.0$ & $0.0$ & $22.6$ & $\mathbf{0.84}$\\
\midrule
\multicolumn{6}{c}{Hardware: $20$ trials per method} \\ \cmidrule(lr){1-6}
HPA only & $65.0$ & $35.0$ & $0.0$ & $18.0$ & $0.63$\\
HAA only & $100.0$ & $0.0$ & $0.0$ & $28.1$ & $\underline{0.77}$\\
DeSimplex & $95.0$ & $5.0$ & $0.0$ & $24.6$ & $\mathbf{0.85}$\\
\bottomrule
\end{tabular}
\end{table}

\subsubsection{Results}
\label{sec:quadrotor_sim_results}\label{sec:quadrotor_real}
\textbf{Simulation.} We simulated $30$ scenarios in a $5\times7$~m
arena with $0$--$8$ pillars. Within each scenario, we used the same
wind and model errors for all three methods. The wind varied
sinusoidally along each horizontal axis with an amplitude of
$0.5$--$1$~m/s. The controller's mass and inertia estimates differed
from the simulated values by up to $5\%$. We assumed zero planning
latency.

With HPA~only, five of the $30$ flights ended in a collision
(Table~\ref{tab:quad_results}).
In each of these scenarios, DeSimplex switched to HAA and reached
the goal. Fig.~\ref{fig:quad_comparison_sim} shows one such scenario.
DeSimplex and HAA~only completed all $30$ flights without collision.
Mean flight time was $22.6$~s with DeSimplex, $30.0$~s with HAA~only,
and $15.4$~s over the $25$ successful flights with HPA~only.

\textbf{Hardware.} The $20$ matched scenarios had up to five pillars.
External safety interventions ended seven flights with HPA~only
and one with DeSimplex~(Table~\ref{tab:quad_results}).
HAA~only completed all $20$ flights. Mean flight time was $24.6$~s
for the $19$ successful DeSimplex flights and $28.1$~s for HAA~only.
Fig.~\ref{fig:quad_real_comparison} shows a successful flight in which
HPA resumed control after HAA guided the quadrotor past the pillars.
We hypothesize that the safety stop with DeSimplex occurred because
the onboard map overestimated obstacle clearance by more than the
$0.15$~m perception margin in \eqref{eq:quad_effective_radius}. This observation is consistent with the statistical nature of the
perception margin, which was calibrated to cover approximately
$95\%$ of the measured depth errors.

\subsection{Push--T Manipulation}
\label{sec:pusht}
\subsubsection{Task and Safety Specification}
\begin{figure*}[!t]
\centering
\includegraphics[width=\textwidth]{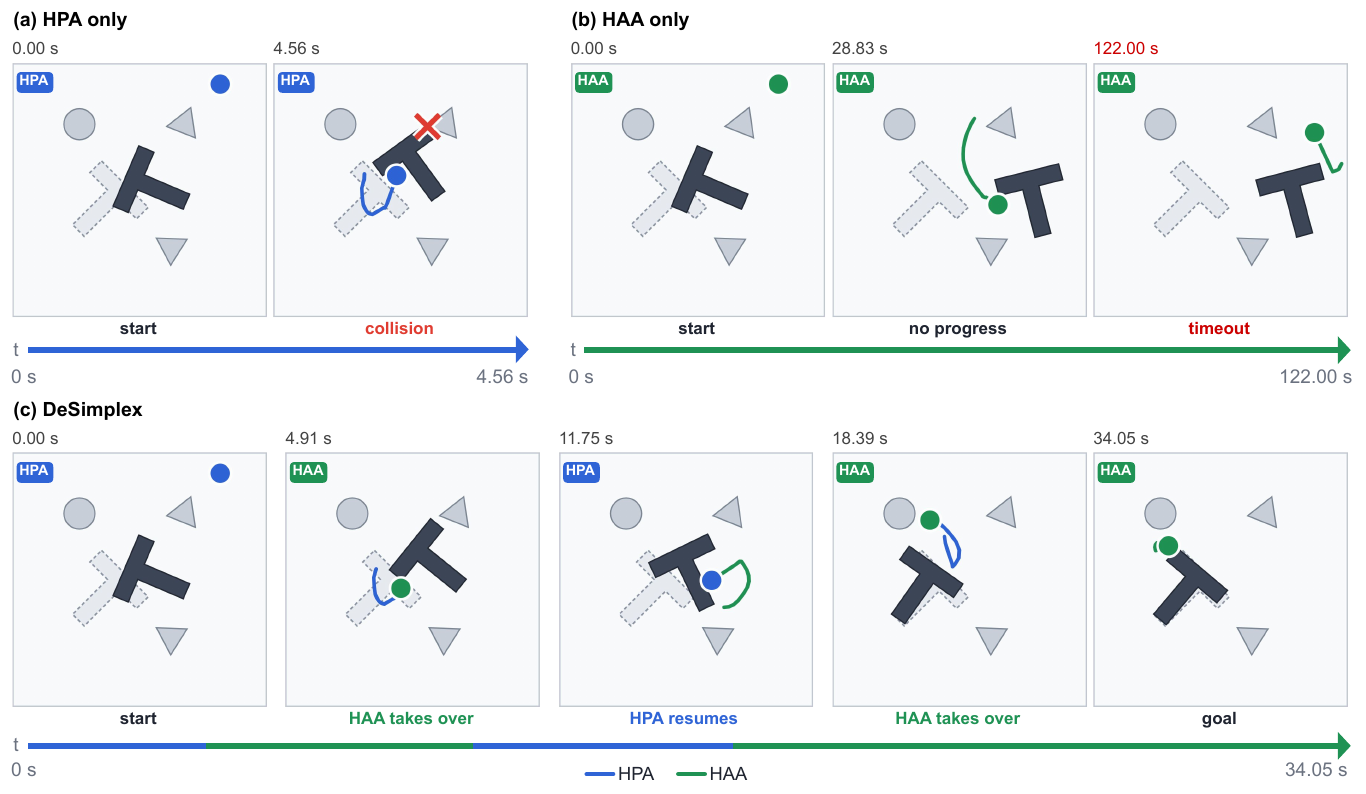}
\caption{\space Push--T in simulation. (a)~With HPA~only, the block struck a
triangular obstacle. (b)~With HAA~only, the trial ended at the $600$-step
limit. (c)~DeSimplex reached the goal during the second HAA intervention.
Blue and green indicate HPA and HAA control, respectively. Dashed
outlines mark the goal pose. Timestamps include controller computation time.}
\label{fig:pusht_comparison_sim}
\par\medskip
\includegraphics[width=\textwidth]{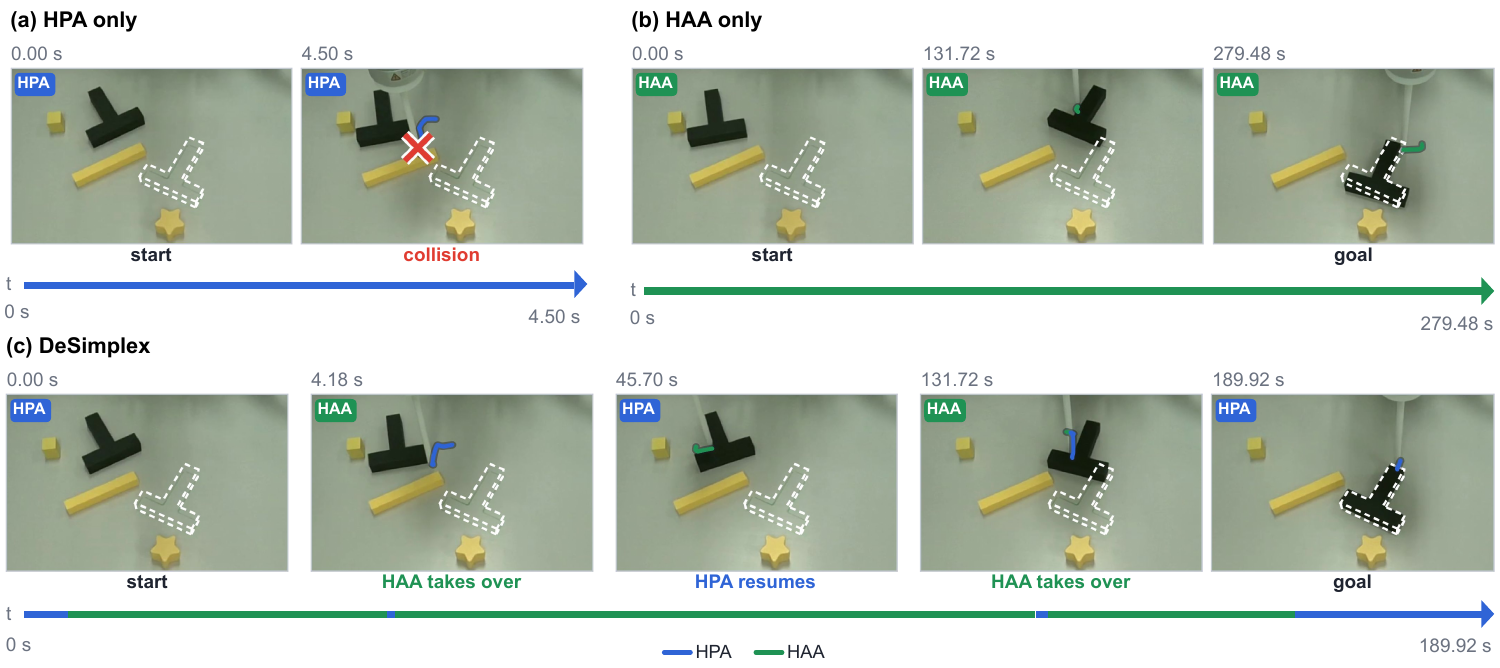}
\caption{\space Push--T on the xArm~7. (a)~With HPA~only, the trial ended in contact
with the yellow bar. The frames at $131.72$~s compare progress under
(b)~HAA~only and (c)~DeSimplex. The timeline in (c)~shows all three
HAA interventions. The keyframes capture the first and third.}
\label{fig:pusht_real_comparison}
\end{figure*}

In Push--T, a robot uses a circular pusher to move a T-shaped block to a target
pose among obstacles (Fig.~\ref{fig:pusht_comparison_sim}). Both HPA and HAA specify
target positions for the pusher. The pusher must touch the block to move it,
but neither the pusher nor the block may touch an external obstacle.

In simulation, the workspace measures $512\times512$ pixels (px). The state
and control input are
\begin{equation}
\begin{aligned}
x_k&=\big((p^a_k)^\top,(v^a_k)^\top,(p^b_k)^\top,
            \theta^b_k,(v^b_k)^\top,\omega^b_k\big)^\top,\\
u_k&=p_k^{\mathrm{tgt}}\in\mathcal U=[0,512]^2,
\end{aligned}
\label{eq:pusht_state}
\end{equation}
where $a$ and $b$ denote the pusher and block, respectively.
Each $0.1$-s step of $f$ in \eqref{eq:dynamics} includes low-level
tracking of $u_k$ and contact dynamics simulated in Pymunk.
We limited the pusher speed to $300$~px/s.

Let $\mathcal F^a$ and $\mathcal F^b$ denote the footprints of the pusher and
block, respectively, and $\mathcal O$ the set of stationary obstacles.
At every step, both footprints must satisfy
\begin{equation}
\mathcal F^a(x_k)\cap\mathcal O=\varnothing,
\qquad\mathcal F^b(x_k)\cap\mathcal O=\varnothing.
\label{eq:pusht_safety}
\end{equation}
Coverage $C(x_k)$ is the fraction of the goal area covered by the block.
In simulation, success required $0.85$ coverage within both $600$ steps and
$300$~s of task time. Each step added $0.1$~s of simulated motion plus
controller computation time. We used ground-truth geometry to detect
obstacle contact and ended the trial on contact.

For the hardware experiments, we equipped an xArm~7 with a pusher of radius
$6$~mm and used a $120\times120\times24$-mm block
(Fig.~\ref{fig:pusht_real_comparison}). Three RealSense D455 cameras observed
the scene. We used a $512\times512$~mm planning frame and limited the
pusher speed to $100$~mm/s. In the real-world trials, perception error
alone could reduce measured coverage to nearly $0.85$ even when the
block rested on the goal. We therefore lowered the success threshold to
$0.80$. A trial succeeded if coverage reached this threshold within
$600$~s and the operator observed no obstacle contact.

\subsubsection{High-Assurance Autonomy}
\label{sec:pusht_haa}
HAA uses the estimated block pose and obstacle geometry to select a push
and plan the approach to its starting point. HAA limits pusher speed to
$150$~px/s in simulation and $40$~mm/s on hardware.

\emph{Perception and uncertainty calibration.}
In simulation, all methods received noisy RGB images and the pusher state.
The true block pose and obstacle geometry were unavailable to the controllers.
Because the obstacles are stationary, HAA extracts their contours from color
masks in the initial image and pads the contours to form $\hat{\mathcal O}$.
At each step, HAA estimates the block pose by normalized cross-correlation
with templates and computes the block velocity by finite differences.
If detection is unreliable, the pusher holds its position. On hardware,
HAA estimates the block pose from two overhead views and detects obstacles
before each trial.

Errors in either the block pose or the obstacle geometry can cause HAA to
overestimate clearance. Let $s^T$ and $s^O$ be the smallest radii by which
the estimated block footprint $\hat{\mathcal F}^b$ and obstacle set
$\hat{\mathcal O}$ must be inflated to cover their true counterparts.
The true clearance then satisfies
\begin{equation}
d(\mathcal F^b,\mathcal O)\geq
 d(\hat{\mathcal F}^b,\hat{\mathcal O})-(s^T+s^O).
\label{eq:pusht_triangle}
\end{equation}
We applied split conformal calibration~\cite{angelopoulos2021gentle} to the
joint score $s^T+s^O$ using $4{,}000$ simulation frames ($\varepsilon=0.01$)
and $26$ hardware placements ($\varepsilon=0.05$). Under exchangeability,
the resulting perception margin $q_{\mathrm{perc}}$ satisfies
$s^T+s^O\leq q_{\mathrm{perc}}$ with probability at least $1-\varepsilon$
on a new static frame.

HAA combines the calibrated perception margin with empirical margins for
dynamics uncertainty to set two minimum clearances from obstacles.
We measure $r_T$ from the block boundary and $r_a$ from the pusher center,
so $r_a$ includes the pusher radius. A separate planning buffer $r_w$
limits how close the block can come to a wall. We define
\begin{equation}
\mathrm{clear}(x;r_T,r_a,r_w)\ \Longleftrightarrow\
\begin{cases}
d(\hat{\mathcal F}^b,\hat{\mathcal O})\geq r_T,\\
d(p^a,\hat{\mathcal O})\geq r_a,\\
d_{\mathrm{wall}}(\hat{\mathcal F}^b)\geq r_w.
\end{cases}
\label{eq:pusht_clear}
\end{equation}

\emph{Push planning.}
To choose the pusher target in \eqref{eq:pusht_state}, HAA enumerates
candidate pushes. Each candidate specifies a starting point $s$ and a
direction $d$. The starting points lie on a ring around the estimated
block, offset from its boundary by the pusher radius plus $q_{\mathrm{perc}}$.
Each pair $(s,d)$ fixes the nominal target $\bar u$ for all $H=8$ steps
of the push. In the following OCP, $i=0$ denotes the start of the push,
when the pusher is assumed to be at rest at $s$.
\begin{align}
\min_{s,d,\bar u}\quad &\sum_{i=1}^{H}\ell(\bar x_{i|k})\notag\displaybreak[1]\\
\mathrm{s.t.}\quad
&\bar u=\Pi_{\mathcal U}(s+\ell_kd),\notag\\
&\bar x_{0|k}=(s,0,\hat p^b_k,\hat\theta^b_k,\hat v^b_k,\hat\omega^b_k),\notag\\
&\bar x_{i+1|k}=f(\bar x_{i|k},\bar u),\quad i=0,\ldots,H-1,\notag\\
&\mathrm{clear}(\bar x_{i|k};r_T,r_a,\bar r_{w,k}),\quad i=0,\ldots,H,\notag\\
&\big([s,\bar u]\oplus\mathbb B(r_a)\big)\cap\hat{\mathcal O}=\varnothing.
\label{eq:pusht_ocp}
\end{align}
The Euclidean projection $\Pi_{\mathcal U}$ onto $\mathcal U$ clips
each target coordinate to the workspace bounds.
The last constraint keeps the entire line segment $[s,\bar u]$ at least
$r_a$ from the estimated obstacles.
The push length $\ell_k$ decreases near the goal to limit overshoot.
Setting $\bar r_{w,k}=\min(r_w,d_{\mathrm{wall},k})$ allows a block already
within the wall buffer to maintain or increase its current clearance.

HAA ranks feasible pushes using the stage cost
\begin{equation}
\begin{aligned}
\ell(\bar x_i)={}&-q_CC(\bar x_i)+q_pd_i^p
                  +\sum_{o\in\hat{\mathcal O}}q_oe^{-d_i^o/\tau}\\
&+q_\theta e^{-d_i^p/\rho}
       \max(0,|\Delta\theta_i|-\delta_\theta)^2,
\end{aligned}
\label{eq:pusht_cost}
\end{equation}
where $d_i^p=\|c_i^b-c_{\mathcal G}\|_2/512$ is the normalized distance
between the block and goal centroids, and $d_i^o$ is the distance from
the block boundary to obstacle $o$. The orientation term penalizes wrapped
errors $\Delta\theta_i$ beyond the tolerance $\delta_\theta$ as the block
approaches the goal. The coefficients $q_C,q_p,q_o,q_\theta$ are weights,
and $\tau,\rho$ are decay scales.

HAA reevaluates the best candidates with a two-push lookahead. If no
second push is feasible, it retains the best single push. In either case,
HAA replans after the first push. Let $s^\star$ and $\bar u^\star$
denote the starting point and target of that push.

Since \eqref{eq:pusht_ocp} omits the approach to $s^\star$, HAA plans
it separately with MPPI. HAA then sets
$u_k=s^\star$ to slow the pusher and proposes $u_k=\bar u^\star$ for
each of the $H$ push steps. Before issuing any target, HAA predicts
the next state and three braking steps from the current state. If any
prediction violates \eqref{eq:pusht_clear} with $r_w=0$ or the approach
would bring the pusher into contact with the block, HAA holds the
current position ($u_k=p^a_k$).

\begin{samepage}
\emph{Control.}
In simulation, a proportional--derivative (PD) controller tracks each
accepted target $u_k$. At each $0.01$-s substep, it computes the
pusher acceleration command
\[
  \ddot p^a_{\mathrm{cmd}}=k_p(u_k-p^a)-k_v v^a,
\]
where $k_p=100$~s$^{-2}$ and $k_v=20$~s$^{-1}$. The simulator integrates
this command to update the pusher velocity and enforces the speed limit.
On hardware, a $200$-Hz servo loop tracks the accepted HAA targets.\par
\end{samepage}

\subsubsection{High-Performance Autonomy}
HPA uses a Diffusion Policy implemented in
LeRobot~\cite{chi2025diffusion,cadene2024lerobot} to predict a sequence of
target positions for the pusher. We trained separate policies for simulation
and hardware.

In simulation, the policy takes a history of RGB images and the pusher
position as input. We fine-tuned it on $500$ HAA demonstrations generated
with access to the true state. For hardware, we trained a three-camera
policy on $272$ teleoperated demonstrations. The arm tracks each predicted
position at its scheduled time.

\subsubsection{Runtime Switching Logic}
\label{sec:pusht_switching}
The monitor uses $N_r=3$ and $N_m=2$. For each proposed HPA action,
it checks whether the nominal successor and the three predicted braking
states satisfy \eqref{eq:pusht_clear} with an additional clearance margin.
The first stage of the HAA planner must also find a feasible push from
the braking endpoint. If either check fails, DeSimplex discards the
queued HPA actions and brakes for two steps. For re-engagement, HAA
must remain feasible and the clearances must meet stricter thresholds
based on the reductions observed over two HPA steps. The monitor checks
these conditions after each HAA action. If both hold, HPA resumes on
the next step.

In simulation, the monitor checks one HPA step per update. On hardware,
the arm can advance up to two control steps along the previously checked
trajectory during policy inference and monitoring. To cover this delay,
the monitor checks the next three HPA steps at each update. The arm
pauses while HAA plans a push.

\begin{table}[t]
\centering
\caption{Push--T main results: $200$ simulation and $23$ hardware trials per method,
with separately trained HPA policies. SCT uses the three methods shown.}
\label{tab:pusht_results}
\setlength{\tabcolsep}{4pt}
\begin{tabular}{lccccc}\toprule
Method & SR (\%) $\uparrow$ & CR (\%) $\downarrow$ & TR (\%) $\downarrow$ & Time (s) $\downarrow$ & SCT $\uparrow$ \\\midrule
\multicolumn{6}{c}{Simulation: $200$ trials per method} \\ \cmidrule(lr){1-6}
HPA only & $67.0$ & $32.5$ & $0.5$ & $12.1$ & $\underline{0.67}$\\
HAA only & $97.5$ & $0.0$ & $2.5$ & $31.7$ & $0.51$\\
DeSimplex & $96.0$ & $0.0$ & $4.0$ & $19.8$ & $\mathbf{0.84}$\\
\midrule
\multicolumn{6}{c}{Hardware: $23$ trials per method} \\ \cmidrule(lr){1-6}
HPA only & $52.2$ & $47.8$ & $0.0$ & $34.2$ & $\underline{0.49}$\\
HAA only & $82.6$ & $0.0$ & $17.4$ & $167.3$ & $0.35$\\
DeSimplex & $82.6$ & $0.0$ & $17.4$ & $82.7$ & $\mathbf{0.69}$\\
\bottomrule
\end{tabular}
\end{table}

\subsubsection{Results}
\label{sec:pusht_sim_results}\label{sec:pusht_real}
We used the same workstation (AMD Ryzen~9 5950X CPU and NVIDIA
RTX~4090 GPU) for all trials in simulation and on the xArm~7.

\textbf{Simulation.} The $200$ simulated scenarios had randomized starts
and up to three obstacles (circles, rectangles, triangles, or thin walls)
of random sizes and orientations. We ran the methods sequentially on the
otherwise idle workstation. Task time $T_j=\sum_k T^{\mathrm{ctrl}}_{j,k}+0.1N_j$
excluded perception, rendering, environment stepping, and warmup.

With HPA~only, $65$ of the $200$ trials ended in obstacle contact
(Table~\ref{tab:pusht_results}). The pusher struck an obstacle in $45$ trials
and the block did so in $20$. DeSimplex completed $58$ of these $65$
scenarios and reached the $600$-step limit in the other seven.
DeSimplex and HAA~only completed $192$ and $195$ trials, respectively.
Neither method recorded an obstacle contact in any of the $200$ trials.
Both succeeded in $190$ scenarios, with five additional successes for
HAA~only and two for DeSimplex.
Fig.~\ref{fig:pusht_comparison_sim} shows a representative simulation trial.

{T}able~\ref{tab:pusht_results} reports mean task time over each method's
successful trials. In the $190$ scenarios both methods completed,
DeSimplex took $19.4$~s on average, $38\%$ less than HAA~only
($31.5$~s). Much of the time gain comes from fewer expensive HAA solves.
Mean computation time per successful trial fell from $17.9$~s with
HAA~only to $7.5$~s with DeSimplex.

HPA controlled the pusher for $75\%$ of all DeSimplex steps. Note that
in the $113$ scenarios with no HAA takeover, mean controller computation
time was $33$~ms per step with DeSimplex and $19$~ms with HPA~only.

All eight unsuccessful DeSimplex trials reached the $600$-step limit.
After regaining control, HPA repeatedly steered the pusher back toward
the same obstacle, triggering further interventions. With HAA~only, five
trials timed out because persistent errors in the estimated block pose
caused the pusher to miss the intended corner of the block.

\textbf{Hardware.} We evaluated all three methods from the same $23$
starting configurations with $0$--$4$ obstacles. DeSimplex and HAA~only
each completed $19$ of $23$ trials and timed out in four. Neither
recorded an obstacle contact. All $11$ failures with HPA~only involved
obstacle contact. On successful trials, mean completion time was
$82.7$~s with DeSimplex and $167.3$~s with HAA~only
(Table~\ref{tab:pusht_results}).
Fig.~\ref{fig:pusht_real_comparison} shows a representative hardware trial.

\subsection{Discussion Across Platforms}

The three platforms differ substantially in their dynamics,
sensing modalities, and task requirements. Nevertheless,
DeSimplex architecture accommodates LiDAR-based ground navigation,
stereo-based aerial navigation, and vision-based contact-rich
manipulation. Across these platforms, the monitor evaluates whether
the proposed HPA action preserves recoverability using the
platform-specific HAA.

Across all three tasks, DeSimplex recorded fewer safety violations
than HPA~only and achieved shorter mean completion times on
successful trials than HAA~only. The sources of these performance
gains varied across tasks. In navigation, HPA could exceed the
conservative HAA speed limits whenever recovery remained feasible.
In Push--T, selective intervention also reduced computation time
by avoiding unnecessary HAA planning calls.

The experiments also highlight the importance of uncertainty
calibration and recovery behavior. On the quadrotor, perception
errors may have exceeded the empirically calibrated safety margin.
In Push--T, repeated interventions sometimes maintained obstacle
clearance without advancing the block toward the goal.
These observations suggest that the effectiveness of DeSimplex
depends on both the accuracy of the uncertainty characterization
and the ability of HAA to facilitate continued task progress.

\section{Conclusion}\label{sec:conclusion}
We present DeSimplex, a runtime assurance architecture that coordinates learned high-performance autonomy (HPA) and uncertainty-aware high-assurance autonomy (HAA). We formulate HAA to explicitly incorporate perception and dynamics uncertainty into planning and control, enabling a feasible plan to provide a one-step probabilistic safety certificate. Based on this certificate, DeSimplex allows HPA to operate beyond the HAA safety envelope as long as recovery can be guaranteed within a finite number of steps. Under the stated assumptions, we prove that the proposed decision logic preserves recoverability and satisfies the prescribed collision-risk bound at each step without requiring a safety proof for HPA.

We demonstrate the applicability of DeSimplex across robotic platforms through simulation and hardware experiments in ground navigation, aerial navigation, and contact-rich manipulation.
Across these tasks, DeSimplex reduces the rate of safety violations by $86$--$100\%$ relative to HPA~only and shortens mean completion time on successful trials by $12$--$51\%$ relative to HAA~only.
DeSimplex also achieves the highest SCT across all three hardware platforms.

Future work will address localization uncertainty and dynamic obstacles and develop belief updates that preserve recoverability. The same framework may also guide test-time adaptation, with proposed actions remaining subject to runtime supervision.

\end{document}